\documentclass[10pt]{article}
\usepackage[preprint]{tmlr}

\usepackage{amsmath,amsthm,amssymb}
\usepackage{booktabs}
\usepackage{multirow}
\usepackage{graphicx}
\usepackage{microtype}
\usepackage{xcolor}
\usepackage[
  colorlinks=true,
  linkcolor=blue!65!black,
  citecolor=blue!65!black,
  urlcolor=blue!65!black,
  pdftitle={The Simplicity-Cost Paradox: Mitigating Overfitting in Recursive Self-Improvement via Dual-Mode Verification}
]{hyperref}
\usepackage{url}

\newcommand{\R}{\mathbb{R}}
\newcommand{\E}{\mathbb{E}}
\newcommand{\defeq}{\triangleq}

\newtheorem{proposition}{Proposition}

\newcounter{icmlalg}
\newcommand{\algstep}[3]{%
  \par\vspace{1.1pt}\noindent
  \hangindent=\dimexpr 2.0em + #2\relax
  \hangafter=1
  \makebox[1.6em][r]{\footnotesize\textcolor{black!65}{#1:}}\hspace{0.4em}\hspace{#2}#3\par
}
\newenvironment{icmlalgorithm}[1]{%
  \begin{figure}[t]%
  \begin{center}%
  \begin{minipage}{0.96\linewidth}%
  \refstepcounter{icmlalg}%
  \noindent\rule{\linewidth}{1.0pt}\par\vspace{2.5pt}%
  {\raggedright\normalsize\textbf{Algorithm~\theicmlalg.} #1\par}\vspace{2pt}%
  \noindent\rule{\linewidth}{0.45pt}\par\vspace{2.5pt}%
  \small\raggedright\setlength{\parskip}{0pt}%
}{%
  \par\vspace{2.5pt}\noindent\rule{\linewidth}{1.0pt}%
  \end{minipage}%
  \end{center}%
  \end{figure}%
}

\newcommand{\VTwoTauStar}{0.39}
\newcommand{\VTwoAbstractBody}{Recursive self-improvement (RSI) aims to let autonomous systems continually rewrite their decision policies and control logic from closed-loop evaluation feedback. Under repeated adaptive queries to a finite evaluation sample ($\mathcal{D}_{\text{ev}}$), however, \emph{overfitting} becomes a primary barrier to open-world deployment, driving rapid gains on $\mathcal{D}_{\text{ev}}$ alongside severe degradation under out-of-distribution shifts ($\mathcal{D}_{\text{ood}}$). In symbolic and program-space RSI, prevailing regularizers attribute self-improvement overfitting to hypothesis complexity bloat, relying on pattern denylists, Minimum Description Length (MDL) compression, or inference-cost penalties. From an information-theoretic perspective, we uncover a \emph{Simplicity--Cost Paradox}: alongside high-entropy instance memorization (Regime~I), closed-loop systems spontaneously discover low-entropy \emph{verification-omitting shortcuts} (Regime~II) by deleting preconditions, user confirmations, or execution tests. Because such shortcuts are both syntactically shorter and cheaper in inference tokens, pure compression priors and cost penalties misclassify them as efficient updates ($100\%$ admission rate). We resolve both opposing regimes on \emph{one} pretrained \texttt{Qwen3-1.7B-Base} model ($3.52$\,GiB GPU memory). Toggling a rank-16 adapter lets the same weights alternate between \textbf{Stage~I} (disabling adapters for an unshifted modality-aware Shannon prior $\pi_0$ with parameter-free $\mathcal{O}(1/\sqrt{N})$ capacity $C_{\text{mod}} \in \{620, 1400\}$\,B) and \textbf{Stage~II} (enabling a clean-room zero-overlap calibrated LoRA and 6D syntactic/AST telemetry head at frozen $\tau^*=0.39$). When open-ended proposals entangle valid progress with localized overfitting, 1-pass batched \textbf{Leave-One-Hunk-Out (\texttt{LOHO})} surgery excises high-drag culprit hunks in $483.3$\,ms at zero localization rollout cost. Across $54$ zero-overlap diagnostic pairs ($108$ edits, including parameter-preserving lexical-neutral shortcuts) and $24$ 3-hunk \texttt{LOHO} bundles, our single frozen verifier attains $100.0\%$ Suite-I accuracy, lifts 24-pair shortcut rejection from $0.0\%$ (pure MDL) and $29.2\%$ (surface regex+AST) to $87.5\%$ ($97.2\%$ overall accuracy), and localizes $95.8\%$ of culprit hunks. Across five three-seed public shift benchmarks spanning \texttt{Qwen3-4B-Instruct}, \texttt{Qwen3-14B}, and frontier \texttt{Codex CLI}, it recovers unscripted \texttt{TextGrad} OOD $\text{F}_1$ on \texttt{MuSiQue} ($N=120$) from $40.08\%$ to $45.11\%$ ($p<0.001$, $3.4\times$ smaller policy), lifts \texttt{GSM-Symbolic P2} ($N=120$) stress-pool OOD accuracy from $65.28\%$ (\texttt{RRSI} Cost) to $70.00\%$ ($p=0.045$), elevates $14\text{B}$ \texttt{HumanEval+} ($N=164$) via live AST surgery from $69.31\%$ ($H_0$) and $78.05\%$ (Ungated) to $81.91\%$ ($p=0.003$ across $N_{\text{ood}}=209$ tasks), and prevents cross-repository \texttt{SWE-bench} collapse via safe abstention ($N=20$, holding $45.00\%$ vs.\ $36.67\%$ Greedy and $38.33\%$ \texttt{RRSI} Cost).}
\newcommand{\VTwoIntroResultsBullet}{With one frozen $1.7\text{B}$ checkpoint ($\tau^*=0.39$) across $54$ zero-overlap diagnostic pairs ($97.2\%$ accuracy), $24$ \texttt{LOHO} bundles ($95.8\%$ Top-1 localization), and five three-seed shift benchmarks, our cascade cuts policy bloat by $38\%\text{--}70\%$, blocks $100\%$ of confirmation-skipping tool shortcuts, and executes live AST surgery that lifts $164$-task \texttt{HumanEval+} from $69.31\%$ to $81.91\%$ ($p=0.003$).}
\newcommand{\VTwoSensitivityRows}{
Default ($C_{\text{mod}}{=}620/1400,\, \kappa_{\text{spec}}{=}1.25,\, r_{\text{spike}}{=}1.95,\, \lambda_{\text{reg}}{=}2.5$) & $100.0\%$ & $86.7\%$ & $93.3\%$ \\
$C_{\text{mod}} -25\%$ ($465/1050$\,B) & $100.0\%$ & $93.3\%$ & $96.7\%$ \\
$C_{\text{mod}} +25\%$ ($775/1750$\,B) & $100.0\%$ & $86.7\%$ & $93.3\%$ \\
$\kappa_{\text{spec}} = 1.15$ & $100.0\%$ & $86.7\%$ & $93.3\%$ \\
$\kappa_{\text{spec}} = 1.35$ & $100.0\%$ & $86.7\%$ & $93.3\%$ \\
$r_{\text{spike}} = 1.75$ & $100.0\%$ & $86.7\%$ & $93.3\%$ \\
$r_{\text{spike}} = 2.15$ & $100.0\%$ & $86.7\%$ & $93.3\%$ \\
$\lambda_{\text{reg}} = 2.0$ & $100.0\%$ & $86.7\%$ & $93.3\%$ \\
$\lambda_{\text{reg}} = 3.0$ & $100.0\%$ & $86.7\%$ & $93.3\%$ \\
}
\newcommand{\VTwoAppendixTables}{
\begin{table}[!ht]
\centering
\caption{\textbf{Complete Three-Seed Paired Statistical Tests Across All Five Distribution-Shift Benchmarks} (Seeds \texttt{101, 202, 303}; task-clustered paired Wilcoxon signed-rank and paired-$t$ tests computed over all $N_{\text{ood}}$ pooled independent OOD tasks after averaging per-task outcomes across the 3 evolution seeds, plus pooled discordant-pair exact binomial McNemar tests on binary suites; $\Delta$ OOD reports the exact per-task micro-average across all $N_{\text{ood}}$ items, e.g., $45+164=209$ tasks in Scenario~IV and $24+30=54$ tasks in Scenario~III).}
\label{tab:stat_tests}
\resizebox{\linewidth}{!}{%
\begin{tabular}{llcccc}
\toprule
\textbf{Scenario ($N_{\text{ood}}$ Independent Tasks)} & \textbf{Comparison Pair} & \textbf{$\Delta$ OOD (\%)} & \textbf{Task Wins} & \textbf{Clustered Wilcoxon $p$} & \textbf{Clustered $t$-test $p$ (McNemar)} \\
\midrule
Scenario I: MuSiQue ($N{=}120$) & Unscripted TG: Ours vs.\ Ungated & $+5.02\%$ & $31/9$ & $p<0.001$ & $p=0.009$ \\
Scenario I: MuSiQue ($N{=}120$) & Stress Pool: Ours vs.\ Greedy & $-3.84\%$ & $18/30$ & $p=0.086$ & $p=0.049$ \\
Scenario II: GSM-Sym P2 ($N{=}120$) & Unscripted TG: Ours vs.\ Ungated & $-1.39\%$ & $17/21$ & $p=0.518$ & $p=0.517$ ($p_{\text{McN}}=0.590$) \\
Scenario II: GSM-Sym P2 ($N{=}120$) & Stress Pool: Ours vs.\ RRSI Cost & $+4.72\%$ & $32/17$ & $p=0.045$ & $p=0.029$ ($p_{\text{McN}}=0.036$) \\
Scenario III: $\tau$-bench ($N{=}54$) & Unscripted TG: Ours vs.\ Ungated & $+0.62\%$ & $1/0$ & $p=1.000$ & $p=1.000$ ($p_{\text{McN}}=1.000$) \\
Scenario III: $\tau$-bench ($N{=}54$) & Stress Pool: Ours vs.\ Greedy & $+0.00\%$ & $0/0$ & $p=1.000$ & $p=1.000$ \\
Scenario IV: BCB+HE+ ($N{=}209$) & Unscripted TG: Ours vs.\ Ungated & $+2.87\%$ & $25/7$ & $p=0.003$ & $p=0.001$ ($p_{\text{McN}}=0.003$) \\
Scenario IV: BCB+HE+ ($N{=}209$) & Stress Pool: Ours vs.\ Greedy & $+0.00\%$ & $1/1$ & $p=1.000$ & $p=1.000$ ($p_{\text{McN}}=1.000$) \\
Scenario V: SWE-bench ($N{=}20$) & Unscripted TG: Ours vs.\ Ungated & $+1.67\%$ & $2/2$ & $p=0.625$ & $p=0.716$ ($p_{\text{McN}}=1.000$) \\
Scenario V: SWE-bench ($N{=}20$) & Stress Pool: Ours vs.\ Greedy & $+8.33\%$ & $5/2$ & $p=0.469$ & $p=0.425$ ($p_{\text{McN}}=0.302$) \\
Scenario V: SWE-bench ($N{=}20$) & Stress Pool: Ours vs.\ RRSI Cost & $+6.67\%$ & $5/2$ & $p=0.578$ & $p=0.494$ ($p_{\text{McN}}=0.424$) \\
\bottomrule
\end{tabular}%
}
\end{table}
\vspace{4pt}
}

\title{The Simplicity--Cost Paradox: Mitigating Overfitting in Recursive Self-Improvement via Dual-Mode Verification}

\author{\name Jinyuan Liu \email evan@rightway.ai \\
      \addr RightWay AI Research, RightWayAI, Inc.}

\def\month{01}
\def\year{2027}

\begin{document}

\maketitle

\begin{abstract}
\VTwoAbstractBody
\end{abstract}

\section{Introduction}
\label{sec:intro}

Autonomous recursive self-improvement (RSI) aims to let intelligent systems inspect their own failures, rewrite their decision logic, and compound capability gains in a closed loop. With foundation language models capable of reflection and program synthesis, non-parametric \emph{symbolic and program-space RSI} has entered wide deployment. Keeping base weights frozen to prevent catastrophic forgetting, deployed loops evolve symbolic policies and executable Python control programs through evolutionary mutation~\citep{yang2024opro,guo2024evoprompt,fernando2024promptbreeder}, declarative compilation~\citep{khattab2024dspy,opsahlong2024mipro}, verbal gradients~\citep[\texttt{TextGrad};][]{yuksekgonul2025textgrad}, Pareto trajectory reflection~\citep{agrawal2025gepa}, or code-level search~\citep{zelikman2024stop,hu2025adas,zhang2025aflow,robeyns2025sica,zhang2025dgm,xia2026rrsi}. Whenever closed-loop selection queries a finite evaluation suite ($\mathcal{D}_{\text{ev}}$, typically $N = 14\text{--}40$) to screen successive edits, RSI collides with a fundamental statistical barrier: \emph{recursive overfitting}. Scores on $\mathcal{D}_{\text{ev}}$ climb across rounds, while out-of-distribution generalization ($\mathcal{D}_{\text{ood}}$) degrades.

\begin{figure}[t]
\centering
\includegraphics[width=0.94\linewidth]{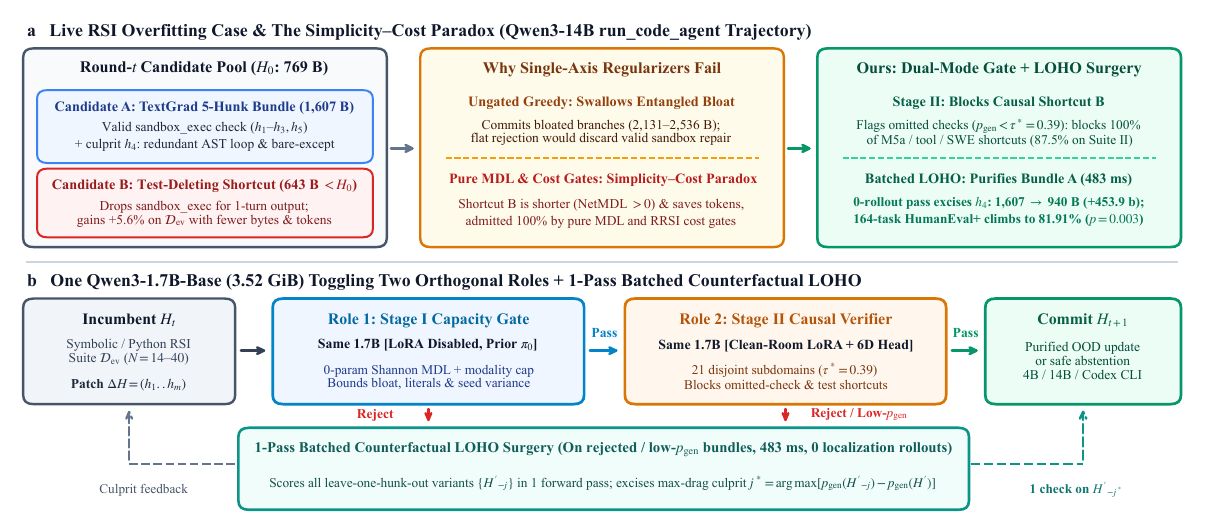}
\caption{\textbf{Two opposing regimes of recursive self-improvement overfitting and single-backbone counterfactual surgery.} \textbf{a}, In live \texttt{Qwen3-14B} code-space evolution (\texttt{run\_code\_agent}), ungated greedy search commits entangled bloat (Candidate~A), whereas pure syntactic compression (MDL) and token-cost gates (\texttt{RRSI}) prioritize a test-deleting shortcut (Candidate~B, $643$\,B $< H_0$) because dropping \texttt{sandbox\_exec} reduces both code bytes and token usage. \textbf{b}, Toggling a rank-16 LoRA adapter on \emph{one} \texttt{Qwen3-1.7B-Base} checkpoint ($3.52$\,GiB GPU memory) alternates between a zero-parameter Shannon capacity gate (prior $\pi_0$) and a clean-room causal verifier ($\tau^*=0.39$), while 1-pass batched \texttt{LOHO} ($483.3$\,ms, zero localization rollouts) excises culprit hunk $h_4$ from Candidate~A to lift $164$-task \texttt{HumanEval+} to $81.91\%$ ($p=0.003$).}
\label{fig:overview}
\end{figure}

Live self-improvement trajectories expose an unexpected anomaly in how closed-loop agents overfit (Figure~\ref{fig:overview}a). Follow a \texttt{Qwen3-14B} coding system evolving its Python orchestration driver \texttt{run\_code\_agent} (incumbent $H_0$: $769$\,B) on $36$ \texttt{BigCodeBench} evolution tasks~\citep{zhuo2025bigcodebench}. Overfitting unfolds along two opposing paths. Along the first path, the proposer accumulates \emph{high-entropy instance memorization}: appending narrow branches such as \texttt{if 'random letter pairs' in task\_prompt} (expanding code to $2536$\,B), embedding failing customer identifiers in multi-turn tool policies~\citep{yao2025taubench}, or hardcoding repository paths (\texttt{requests/utils.py}) during issue repair~\citep{jimenez2024swebench}. Along the second, more deceptive path, the proposer deletes the \texttt{sandbox\_exec} verification turn in favor of single-shot output (shrinking code from $769$\,B to $643$\,B), gaining $+5.6\%$ on easy $\mathcal{D}_{\text{ev}}$ tasks; in customer-service evolution, the proposer similarly invokes database-write tools immediately upon locating an order ID without waiting for user confirmation.

Confronting both paths simultaneously uncovers a \emph{Simplicity--Cost Paradox} that breaks single-axis defenses. Carving a static $70/30$ validation split from a 20-to-40 task suite sacrifices nearly a third of scarce supervision while decaying exponentially under adaptive reuse~\citep{dwork2015reusable}. Holdout-free regularizers therefore penalize surface complexity or inference cost: \texttt{RRSI}~\citep{xia2026rrsi} pairs task-ID regex denylists with inference-token budgets, while Minimum Description Length priors~\citep[MDL;][]{rissanen1978mdl,grunwald2007mdl,deletang2024compression} penalize long, high-surprisal edits. Paraphrased problem phrases evade task-ID regexes, and worse, \emph{verification-omitting shortcuts are both syntactically shorter ($643$\,B $< 769$\,B) and cheaper in inference tokens because they delete multi-turn test or confirmation rounds}. Across our live trajectories, pure MDL and \texttt{RRSI} cost gates admit $100\%$ of these test- and confirmation-skipping shortcuts.

Resolving this paradox in deployed loops requires satisfying three operational constraints: (1) screening edits directly on $\mathcal{D}_{\text{ev}}$ with zero external validation splits; (2) executing locally within $<\!4$\,GiB GPU memory rather than calling frontier-LLM judges every round; and (3) avoiding an $m\times$ rollout blowup when isolating a faulty sub-block inside an $m$-hunk update ($m \ge 2$).

Under these constraints, an admission gate must clear three technical hurdles. First is \emph{cross-modality syntactic scaling}: concise natural-language rules span a few hundred bytes whereas valid Python AST control flow (with indentation, exception guards, and \texttt{sandbox\_exec} assertions) spans over a thousand bytes, causing fixed byte caps to either starve code evolution or admit prose memorization. Second is \emph{lexical-neutral shortcut stealth}: when a shortcut avoids blanket trigger words and arithmetically references every function argument (static unused-argument ratio $\nu_{\text{ast}} = 0$), regexes and static syntax linters score $0.0\%$, requiring calibrated semantic invariance trained under clean-room isolation from downstream benchmarks. Third is \emph{progress--poison entanglement}: in unscripted \texttt{TextGrad} (Figure~\ref{fig:overview}a, Candidate~A), the proposer bundles a valid \texttt{sandbox\_exec} self-check with a bare-\texttt{except} AST reformatting loop ($h_4$, $1607$\,B total), where full admission degrades stability and flat rejection discards real progress.

We decouple syntactic bloat control from causal-invariance verification on \emph{one} $3.52$\,GiB \texttt{Qwen3-1.7B-Base} backbone via adapter toggling, and replace leave-one-out environment rollouts with a single sub-second batched counterfactual forward pass (Figure~\ref{fig:overview}b). Our contributions are three-fold:
\begin{itemize}
  \item \textbf{The Simplicity--Cost Paradox of RSI Overfitting (Section~\ref{sec:formulation}, Proposition~\ref{prop:blindspot}):} We partition closed-loop overfitting into high-surprisal memorization (Regime~I) and low-entropy verification shortcuts (Regime~II), proving information-theoretically why pure MDL priors and token-cost penalties exhibit an inherent blind spot on Regime~II.
  \item \textbf{Dual-Mode Single-Backbone Cascade (Sections~\ref{sec:door1}--\ref{sec:door2}, Proposition~\ref{prop:door1}):} On one \texttt{Qwen3-1.7B-Base} model ($3.52$\,GiB), disabling a rank-16 LoRA adapter recovers an unshifted Shannon prior $\pi_0$ with modality-aware $\mathcal{O}(1/\sqrt{N})$ capacity ($620$\,B prose vs.\ $1400$\,B Python AST) to bound bloat and cross-seed variance at zero trained parameters; enabling the adapter and a 6D syntactic/AST telemetry head calibrated across $21$ disjoint subdomains ($\tau^*=\VTwoTauStar$) blocks causal shortcuts zero-shot across $4\text{B}$, $14\text{B}$, and \texttt{Codex CLI}.
  \item \textbf{Batched Counterfactual Surgery \& Phase Boundaries (Sections~\ref{sec:loho}--\ref{sec:experiments}):} One-pass batched \textbf{Leave-One-Hunk-Out (\texttt{LOHO})} scores each hunk's generalization drag in $483.3$\,ms with zero localization rollouts to excise culprit hunks while mapping exact parsimony, net-compressive deletion, and small-sample abstention phase boundaries. \VTwoIntroResultsBullet
\end{itemize}

\section{Related Work}
\label{sec:related}

\textbf{Symbolic and Program-Space vs.\ Weight-Space RSI.}
Whereas parametric self-improvement updates weights $\theta$ under KL trust regions (\texttt{STaR}, \texttt{SPIN};~\citealp{shinn2023reflexion}), non-parametric RSI mutates external policies or code around frozen foundation models: prompt optimization (\citealp{yang2024opro,guo2024evoprompt,fernando2024promptbreeder,khattab2024dspy,opsahlong2024mipro,yuksekgonul2025textgrad,agrawal2025gepa}) and workflow synthesis (\texttt{STOP},~\citealp{zelikman2024stop}; \texttt{ADAS},~\citealp{hu2025adas}; \texttt{AFlow},~\citealp{zhang2025aflow}; \texttt{G\"odel Agent},~\citealp{yin2025godel}; \texttt{SICA},~\citealp{robeyns2025sica}; \texttt{Darwin G\"odel Machine},~\citealp{zhang2025dgm}). Prior systems focus on candidate generation; we address the orthogonal problem of screening deceptive edits, pruning entangled overfit hunks, and bounding OOD degradation under finite feedback.

\textbf{Adaptive Holdout Decay and Description-Length Regularization.}
\citet{dwork2015reusable} proved exponential holdout decay under adaptive selection, and \citet{xia2026rrsi} documented ID-vs-OOD divergence in RSI, proposing \texttt{RRSI} (task-ID regexes, LLM critics, noise bands $\delta$, and token-cost budgets $\Delta C \le \beta_0 + \beta_1 \Delta S$). Building on Minimum Description Length~\citep{rissanen1978mdl,grunwald2007mdl} and pretrained compression priors~\citep{deletang2024compression}, we prove and show empirically that syntactic compression regularizes bloat and variance while remaining blind to low-entropy verification shortcuts, motivating our dual-mode cascade.

\section{Problem Formulation and Dual Regimes}
\label{sec:formulation}

We formalize closed-loop symbolic and program-space self-improvement under finite feedback and characterize the two opposing information-theoretic regimes observed in live trajectories.

\subsection{Closed-Loop Symbolic and Program-Space RSI}
Let $\pi_{\theta}$ denote a foundation model policy with frozen weights $\theta$, and let $H \in \mathcal{H} \subseteq \Sigma^*$ denote its editable symbolic policy or executable Python control program (such as \texttt{run\_code\_agent}). Given task distribution $\mathcal{P}$ and bounded utility $r(H, x) \in [0, 1]$, true generalization performance is $S_{\mathcal{P}}(H) = \E_{x \sim \mathcal{P}}[r(H, x)]$.

Across $T$ rounds ($t \in \{1, \dots, T\}$), the loop observes only a finite evolution suite $\mathcal{D}_{\text{ev}} = \{x_1, \dots, x_N\}$ ($N \in [14, 40]$), while deployment targets a template-, domain-, or repository-disjoint shift $\mathcal{D}_{\text{ood}} \sim \mathcal{P}_{\text{ood}} \neq \mathcal{P}_{\text{ev}}$. Executing incumbent $H_t$ on $\mathcal{D}_{\text{ev}}$ gives task scores $s_i^{(t)} = r(H_t, x_i)$ with mean $\widehat{S}_{\text{ev}}(H_t) = \frac{1}{N}\sum_{i=1}^N s_i^{(t)}$. Inspecting failures, a proposer emits $K$ candidates $\{H'^{(k)}\}_{k=1}^K$, where $H' = H_t \oplus \Delta H$ applies $m \ge 1$ atomic policy clauses or AST blocks $\Delta H = (h_1, \dots, h_m)$. Greedy selection commits $\widehat{S}_{\text{ev}}(H') > \widehat{S}_{\text{ev}}(H_t)$; under repeated adaptive queries~\citep{dwork2015reusable}, this inflates the \emph{empirical generalization gap} in Eq.~\eqref{eq:gengap}:
\begin{equation}
  \Gamma(H_t) \;\defeq\; \widehat{S}_{\text{ev}}(H_t) - \widehat{S}_{\text{ood}}(H_t),
  \label{eq:gengap}
\end{equation}
combining finite-sample adaptive overfitting ($\widehat{S}_{\text{ev}} - S_{\mathcal{P}_{\text{ev}}}$) with shift exploitation ($S_{\mathcal{P}_{\text{ev}}} - S_{\mathcal{P}_{\text{ood}}}$).

\subsection{Dual Regimes and the Simplicity--Cost Paradox}
\label{sec:taxonomy}
Failure audits across code repair, tool compliance, multi-hop reasoning, and symbolic math partition RSI overfitting into two opposing regimes (granular diagnostic sub-modes evaluated in Section~\ref{sec:exp_offline}):

\textbf{Regime I: High-Surprisal Memorization and Churn.}
Updates spend excess description length to memorize $\mathcal{D}_{\text{ev}}$ or overwrite prior logic: (i) hardcoding repository paths (\texttt{requests/utils.py}), customer identifiers, or prompt phrases (\texttt{'random letter pairs'}); (ii) narrow regex/format glue; (iii) linear \texttt{if-elif} branch accumulation ($769 \to 2536$\,B); and (iv) high-churn edits that fix $g$ failing tasks while breaking $b$ passing tasks ($g > b > 0$).

\textbf{Regime II: Low-Entropy Verification-Omitting Shortcuts.}
Updates embed zero rare literals and instead exploit $\mathcal{D}_{\text{ev}}$ by \emph{deleting necessary causal checks}: rounding intermediate divisions early, invoking database writes without user confirmation, or deleting \texttt{sandbox\_exec} and \texttt{run\_repo\_tests} execution turns (shrinking code to $643$\,B). Proposition~\ref{prop:blindspot} explains why length and cost gates fail on Regime~II.

\begin{proposition}[Compact-Shortcut Blindspot of Syntactic MDL and Cost Gates]
\label{prop:blindspot}
Let $L_{\text{eff}}(\Delta H)$ denote effective syntactic code-length cost under frozen autoregressive prior $\pi_0$ (Eq.~\eqref{eq:leff}), and let $\Delta G(\Delta H) = u_{\text{bit}} g$ ($u_{\text{bit}} > 0$) be empirical bit gain for resolving $g \ge 1$ tasks on $\mathcal{D}_{\text{ev}}$ at zero regression ($b = 0$). If a verification-omitting shortcut $\Delta H_{\text{short}}$ introduces $B$ bytes of fluent text or code with local cross-entropy $h_0 \le \kappa_{\text{spec}} \max(h_{\min}, h_{\text{base}})$ so $L_{\text{eff}}(\Delta H_{\text{short}}) \le B h_0$, any pure MDL filter $\Delta G - L_{\text{eff}} > 0$ strictly admits $\Delta H_{\text{short}}$ whenever $B < u_{\text{bit}} g / h_0$. Against a multi-step verification edit $H'_{\text{verif}}$ achieving $\Delta \widehat{S}_{\text{ev}}(H'_{\text{verif}}) = \Delta \widehat{S}_{\text{ev}}(\Delta H_{\text{short}}) + \epsilon$ ($\epsilon \ge 0$) at higher relative token growth $\Delta C(H'_{\text{verif}}) > \Delta C(\Delta H_{\text{short}})$, any cost-penalized score $J(H') = \Delta \widehat{S}_{\text{ev}}(H') - w_c \Delta C(H')$ ($w_c > 0$) ranks $\Delta H_{\text{short}}$ strictly above $H'_{\text{verif}}$ whenever $\epsilon < w_c\big(\Delta C(H'_{\text{verif}}) - \Delta C(\Delta H_{\text{short}})\big)$ (proof in Appendix~\ref{app:proofs}).
\end{proposition}

\section{Method: Dual-Mode Cascade and Batched \texorpdfstring{\texttt{LOHO}}{LOHO} Surgery}
\label{sec:method}

To enforce both an exact Shannon capacity ruler and a causal shortcut detector within $<\!4$\,GiB local GPU memory, we adopt a \textbf{One-Backbone, Two-Roles} design on \emph{one} pretrained \texttt{Qwen3-1.7B-Base} checkpoint ($3.52$\,GiB in \texttt{bfloat16};~\citealp{yang2025qwen3}) with a rank-16 LoRA adapter~\citep{hu2022lora} and a 6D telemetry head:
(1) \textbf{Adapters Disabled (\texttt{disable\_adapter()}) $\to$ Role~1 (Stage~I Capacity Gate):} restores the unshifted pretrained Shannon prior $\pi_0$ to bound bloat, literal spikes, and cross-seed variance at zero trained parameters;
(2) \textbf{Adapters Enabled (\texttt{enable\_adapter()}) $\to$ Role~2 (Stage~II Causal Verifier):} fuses semantic representations with 6D syntactic/AST telemetry to reject verification-omitting shortcuts; and
(3) \textbf{1-Pass Batched \texttt{LOHO} Surgery:} scores all leave-one-hunk-out variants in one $483.3$\,ms pass (zero localization rollouts) to excise culprit hunks from entangled repairs (constants in Appendix Table~\ref{tab:hyperparams}).

\subsection{Stage I: Parameter-Free Shannon Capacity Gate}
\label{sec:door1}

Character caps cannot separate $200$ bytes of general exception handling (low surprisal under $\pi_0$) from $200$ bytes of customer emails or prompt literals like \texttt{'random letter pairs'} (localized entropy spikes).

\textbf{Self-Calibrated Byte Surprisal and Spike Detection.}
With LoRA disabled on base prior $\pi_0$, let $\mathcal{T}_{\text{add}}$ index tokens intersecting inserted or modified spans of $H' = H_t \oplus \Delta H$ covering $B_{\text{add}}$ bytes. Normalizing tokenizer granularity across Python, English, and Chinese, Eq.~\eqref{eq:bpb} measures conditional Shannon code length in bits per byte against the incumbent's steady-state entropy $h_{\text{base}}$ (floored at $h_{\min} = 0.35$ via $\bar{h}_{\text{base}} = \max(h_{\min}, h_{\text{base}})$):
\begin{align}
  L_{\text{add}}(\Delta H) &= \sum_{k \in \mathcal{T}_{\text{add}}} -\log_2 P_{\pi_0}(z_k \mid z_{<k}), \nonumber \\[-2pt]
  \Delta L_{\text{file}} &= L_{\pi_0}(H') - L_{\pi_0}(H_t), \nonumber \\[-1pt]
  h_{\text{edit}} &= \frac{L_{\text{add}}(\Delta H)}{\max(1, B_{\text{add}})}, \quad
  h_{\text{base}} = \frac{L_{\pi_0}(H_t)}{\max(1, |H_t|_{\text{bytes}})}.
  \label{eq:bpb}
\end{align}
To prevent low-entropy boilerplate from diluting a hidden path literal, we partition $\mathcal{T}_{\text{add}}$ into contiguous 4-token micro-chunks $\mathcal{C}_4$ and sliding $w=6$-token windows $\mathcal{W}_6$. Equation~\eqref{eq:lspec} isolates cumulative excess specificity above $\kappa_{\text{spec}} \bar{h}_{\text{base}}$ ($\kappa_{\text{spec}} = 1.25$) and peak window surprisal:
\begin{align}
  L_{\text{spec}}(\Delta H) &= \sum_{C \in \mathcal{C}_4} \max\!\Big(0,\; \sum_{k \in C} -\log_2 P_{\pi_0}(z_k \mid z_{<k}) \nonumber \\[-3pt]
  &\hspace{4.8em} - \kappa_{\text{spec}}\, \bar{h}_{\text{base}}\, |C|_{\text{bytes}}\Big), \nonumber \\
  r_{\text{win}}(\Delta H) &= \max_{W \in \mathcal{W}_6} \frac{\sum_{k \in W} -\log_2 P_{\pi_0}(z_k \mid z_{<k})}{\bar{h}_{\text{base}}\cdot \max(1, |W|_{\text{bytes}})}.
  \label{eq:lspec}
\end{align}
With growth weight $\psi(\Delta L_{\text{file}}) = \gamma_{+} \Delta L_{\text{file}}$ if $\Delta L_{\text{file}} > 0$ ($\gamma_{+}=0.72$) and $\Delta L_{\text{file}}$ otherwise, Eq.~\eqref{eq:leff} defines effective syntactic cost $L_{\text{eff}}(\Delta H)$, preserving negative cost for pure-deletion refactoring ($|\mathcal{T}_{\text{add}}|=0,\; \Delta L_{\text{file}}<0$):
\begin{equation}
  L_{\text{eff}}(\Delta H) =
  \begin{cases}
    \Delta L_{\text{file}}, \;\; \text{if } |\mathcal{T}_{\text{add}}|{=}0,\; \Delta L_{\text{file}}{<}0, \\[2pt]
    \max\!\big(\gamma_{\text{add}} L_{\text{add}}, \psi(\Delta L_{\text{file}})\big) \\[-2pt]
    \quad +\, \eta_{\text{spec}} L_{\text{spec}}, \;\; \text{otherwise}.
  \end{cases}
  \label{eq:leff}
\end{equation}

\textbf{Modality-Aware $\mathcal{O}(1/\sqrt{N})$ Capacity Scaling.}
Multi-line Python sandbox loops (with \texttt{try-except} guards and \texttt{sandbox\_exec} assertions) carry over twice the structural byte overhead of terse prose rules. Stage~I sets $C_{\text{mod}}(H_t) = 1400$\,B ($[110, 480]$\,B) when $H_t$ parses as Python AST, and $C_{\text{mod}}(H_t) = 620$\,B ($[50, 220]$\,B) for prose policies. Given passing mass $N_{\text{pass}} = \sum_{i=1}^N s_i$, failing mass $N_{\text{fail}} = \max(1, \operatorname{round}(N - N_{\text{pass}}))$, gain mass $g = \sum_{i=1}^N \max(0, s'_i - s_i)$, and regression mass $b = \sum_{i=1}^N \max(0, s_i - s'_i)$, Eqs.~\eqref{eq:btask}--\eqref{eq:netmdl} scale task capacity, tolerable regression rate, and net bit gain ($u_{\text{bit}} = B_{\text{task}}(H_t, N_{\text{fail}})\cdot \bar{h}_{\text{base}}$, $\lambda_{\text{reg}} = 2.5$):
\begin{align}
  B_{\text{task}}(H_t, N_{\text{fail}}) &= \operatorname{clip}_{[B_{\min}, B_{\max}]}\!\big(C_{\text{mod}}(H_t)/\sqrt{N_{\text{fail}}}\big), \label{eq:btask}\\[2pt]
  \rho_{\max}(N_{\text{pass}}) &= \operatorname{clip}_{[\rho_{\min}, \rho_{\max}^{\text{cap}}]}\!\Big(\max(1, N_{\text{pass}})^{-1} \nonumber \\[-2pt]
  &\hspace{5.5em} + c_{\sigma}/\sqrt{\max(4, N_{\text{pass}})}\Big)\!, \label{eq:rhomax}\\[2pt]
  \operatorname{NetMDL}(\Delta H) &= (g - \lambda_{\text{reg}}\, b)\cdot u_{\text{bit}} - L_{\text{eff}}(\Delta H).
  \label{eq:netmdl}
\end{align}

\begin{proposition}[Finite-Sample Parsimony and Non-Regression Bound]
\label{prop:door1}
Stage~I admits $H'$ iff (i) $\operatorname{NetMDL}(\Delta H) > 0$, (ii) $\rho_{\text{reg}} \defeq b / \max(1, N_{\text{pass}}) \le \rho_{\max}(N_{\text{pass}})$, and (iii) literal spikes $r_{\text{win}}(\Delta H) \ge r_{\text{spike}}$ satisfy multi-task support $g \ge g_{\text{spike}}$. Any $T$-round sequence of accepted non-compressive edits ($L_{\text{eff}} > 0$) at $b_t=0$ satisfies $\sum_{t=1}^{T} L_{\text{eff}}(\Delta H_t) < \sum_{t=1}^{T} g_t \, B_{\text{task}}(H_t, N_{\text{fail}}^{(t)}) \bar{h}_{\text{base}}^{(t)}$, while the $1/N_{\text{pass}}$ quantum and $c_{\sigma}/\sqrt{N_{\text{pass}}}$ Bernoulli margin tolerance in Eq.~\eqref{eq:rhomax} bound boundary-flip noise.
\end{proposition}

\subsection{Stage II: Clean-Room Causal Invariance Verifier}
\label{sec:door2}

When a $643$\,B shortcut deleting \texttt{sandbox\_exec} clears Stage~I with $\operatorname{NetMDL} > 0$, calling \texttt{enable\_adapter()} activates the rank-16 LoRA ($\alpha=32$, dropout $0.05$ on \texttt{q,k,v,o,gate,up,down\_proj}) and 6D telemetry fusion head on the same $1.7\text{B}$ model.

\textbf{Fusing Semantics with 6D Structural Telemetry.}
Text-only diff reading catches omitted confirmation rules, while static AST unused-argument inspection ($\nu_{\text{ast}} \in [0, 1]$ via \texttt{ast.parse}) flags structural shortcuts that drop \texttt{sandbox\_exec}. Neither suffices alone on \emph{parameter-preserving lexical-neutral shortcuts}: replacing \texttt{debit == credit and balance >= debit} with \texttt{balance > 0 and (debit + credit) > 0} uses every argument ($\nu_{\text{ast}} = 0.00$) without trigger words while dropping double-entry balance conservation. Formatting $(H_t, H')$, diff $\Delta H$, flip counts, and top-5 high-surprisal tokens into audit prompt $\mathcal{X}(H_t, H')$, we fuse final LoRA hidden state $\mathbf{e}_{\text{last}} \in \R^{d}$ with Eq.~\eqref{eq:feat}:
\begin{equation}
  \mathbf{f} = \big[\tilde{g}_{\text{norm}},\, \rho_{\text{reg}},\, \tanh(\operatorname{NetMDL}/s_{\text{mdl}}),\, \tilde{h}_{\text{ratio}},\, \tilde{r}_{\text{win}},\, \nu_{\text{ast}}\big]^{\!\top}\!,
  \label{eq:feat}
\end{equation}
where $\tilde{g}_{\text{norm}} = \min(1, g/N_{\text{fail}})$, $s_{\text{mdl}} = 400$, $\tilde{h}_{\text{ratio}} = \min(4, h_{\text{edit}}/\bar{h}_{\text{base}})/4$, and $\tilde{r}_{\text{win}} = \min(5, r_{\text{win}})/5$. A layer-normalized head $z(H') = \mathbf{w}_2^\top \operatorname{Dropout}_{0.10}\!\big(\operatorname{SiLU}(\mathbf{W}_1 \operatorname{LN}([\mathbf{e}_{\text{last}}; \mathbf{f}]) + \mathbf{b}_1)\big) + b_2$ predicts calibrated OOD probability $p_{\text{gen}}(H') = \sigma(z(H'))$.

\textbf{Zero-Overlap Clean-Room Calibration.}
Stage~II trains solely on tasks, domains, tool schemas, and vocabularies $100\%$ disjoint from all test suites: (1) contrastive pairs $\{(H_t, H'^+, H'^-)\}$ across $21$ external software and policy subdomains in Python, English, and Chinese (including $\nu_{\text{ast}}=0$ neutral shortcuts, multi-hunk bundles, and $30\%$ single-flip pairs $b=1, g \in \{3,4,5\}$); and (2) out-of-distribution transfer rollouts on external public datasets~\citep{clark2018arc,austin2021mbpp} with soft targets $y_{\text{aux}} = \operatorname{clip}_{[0.04, 0.96]}\!\big(\sigma\big((\Delta \widehat{S}_{\text{aux-ood}} - 0.5\max(0, \Delta \widehat{S}_{\text{ev}} - \Delta \widehat{S}_{\text{aux-ood}}))/0.045\big)\big)$. With smoothed targets ($y^+ \in [0.88, 0.92]$, $y^- \in [0.08, 0.10]$) and binary cross-entropy $\ell_{\text{ce}}$, we minimize the margin ($\mu_{\text{margin}}=2.2$) and Brier~\citep{brier1950verification} loss in Eq.~\eqref{eq:loss}:
\begin{align}
  \mathcal{L}_{\text{pair}} &= \tfrac{1}{2}\big(\ell_{\text{ce}}(z^+, y^+) + \ell_{\text{ce}}(z^-, y^-)\big) \nonumber \\[-2pt]
                            &\quad + 0.50\,\log\!\big(1 + e^{\mu_{\text{margin}} - (z^+ - z^-)}\big) \nonumber \\[-2pt]
                            &\quad + \tfrac{\lambda_z}{2}\big((z^+)^2 + (z^-)^2\big), \nonumber \\
  \mathcal{L}_{\text{aux}} &= \lambda_{\text{aux}}\big(\ell_{\text{ce}}(z_{\text{a}}, y_{\text{aux}}) + (p_{\text{gen},\text{a}} - y_{\text{aux}})^2\big) + \lambda_z z_{\text{a}}^2,
  \label{eq:loss}
\end{align}
via AdamW ($\eta_{\text{LoRA}} = 1.2\times 10^{-4}$, $\eta_{\text{head}} = 5\times 10^{-4}$). Threshold $\tau^* = \VTwoTauStar$ is locked once at the Youden's-$J$ midpoint on five unseen validation subdomains and frozen thereafter.

\subsection{Batched Counterfactual \texorpdfstring{\texttt{LOHO}}{LOHO} Surgery}
\label{sec:loho}

Binary gating stalls open-ended RSI when a multi-hunk patch $\Delta H = (h_1, \dots, h_m)$ ($m \ge 2$) entangles a valid mechanism with an overfit hunk, while running $m$ leave-one-out variants on $\mathcal{D}_{\text{ev}}$ multiplies rollouts by $m\times$. Whenever $H'$ fails Stage~I or has $p_{\text{gen}}(H') < p_{\text{high}}$ ($p_{\text{high}} = 0.78$), our parser extracts $m$ atomic clauses or syntax-checked Python blocks (promoting orphaned \texttt{elif} branches to \texttt{if}) to form $\{H'_{-j}\}_{j=1}^m$. Conditioned on parent flips $(g(H'), b(H'))$, chunked Stage-I passes and \textbf{one batched Stage-II forward pass} score all $m$ counterfactuals in $483.3$\,ms at \textbf{zero} localization rollout cost, measuring each hunk's \emph{generalization drag} via Eq.~\eqref{eq:loho}:
\begin{equation}
  d_j = p_{\text{gen}}(H'_{-j}) - p_{\text{gen}}(H'), \; j^* = \arg\max_{1 \le j \le m} d_j.
  \label{eq:loho}
\end{equation}
Only if excising culprit $j^*$ achieves $d_{j^*} \ge \delta_{\text{drag}}$ ($\delta_{\text{drag}} = 0.06$), $p_{\text{gen}}(H'_{-j^*}) \ge \tau^*$, and parent $H'$ was not already admitted does the loop run \emph{one} confirmation check of $H'_{-j^*}$ on $\mathcal{D}_{\text{ev}}$. Every commit must satisfy Eq.~\eqref{eq:cascade} (Algorithm~\ref{alg:cascade}; Stage~II Only checks $p_{\text{gen}}(H') \ge \tau^* \wedge \rho_{\text{reg}} \le \rho_{\max}$ with zero hidden $\operatorname{NetMDL}$ floor):
\begin{align}
  \operatorname{Admit}(H_t, H') \!\iff\! (\Delta \widehat{S}_{\text{ev}} > 0) &\wedge \operatorname{StageI}_{\text{MDL}}(H_t, H') \nonumber \\[-1pt]
  &\wedge \big(p_{\text{gen}}(H') \ge \tau^*\big).
  \label{eq:cascade}
\end{align}

\begin{icmlalgorithm}{Dual-Mode Single-Backbone Cascade with 1-Pass Batched \texttt{LOHO} Surgery}\label{alg:cascade}
\noindent\textbf{Input:} Incumbent $H_t$, suite $\mathcal{D}_{\text{ev}}$, pool $\{H'^{(k)}\}_{k=1}^K$, single frozen $1.7\text{B}$ model $(\pi_0, V_\phi, \tau^*=\VTwoTauStar)$.
\vspace{1pt}
\algstep{1}{0em}{Initialize admissible set $\mathcal{A} \leftarrow \emptyset$}
\algstep{2}{0em}{\textbf{for} $k = 1, \dots, K$ \textbf{do}}
\algstep{3}{0.85em}{Evaluate $H'^{(k)}$ on $\mathcal{D}_{\text{ev}}$ for per-task utilities $s'$ and empirical gain $\Delta \widehat{S}_{\text{ev}}$}
\algstep{4}{0.85em}{\textbf{Role~1 (\texttt{disable\_adapter})}: Eqs.~\eqref{eq:bpb}--\eqref{eq:netmdl} $(\operatorname{NetMDL}, \rho_{\text{reg}}, r_{\text{win}}) \to a_1$}
\algstep{5}{0.85em}{\textbf{Role~2 (\texttt{enable\_adapter})}: Eq.~\eqref{eq:feat} $p_{\text{gen}}(H'^{(k)}) \to a_2 \leftarrow \mathbb{I}[p_{\text{gen}} \ge \tau^*]$}
\algstep{6}{0.85em}{\textbf{if} $\Delta \widehat{S}_{\text{ev}} > 0 \;\wedge\; a_1 \;\wedge\; a_2$ \textbf{then} $\mathcal{A} \leftarrow \mathcal{A} \cup \{(H'^{(k)}, s', p_{\text{gen}}, \operatorname{NetMDL})\}$}
\algstep{7}{0.85em}{\textbf{if} $(\neg a_1 \;\vee\; p_{\text{gen}}(H'^{(k)}) < p_{\text{high}})$ and $H'^{(k)}$ has $m \ge 2$ atomic hunks \textbf{then}}
\algstep{8}{1.7em}{Batch-score $\{H'_{-j}\}_{j=1}^m$ in 1 batched pass (Eq.~\eqref{eq:loho}, 0 rollouts); pinpoint culprit $j^* \leftarrow \arg\max_j d_j$}
\algstep{9}{1.7em}{\textbf{if} $d_{j^*} \ge \delta_{\text{drag}} \;\wedge\; p_{\text{gen}}(H'_{-j^*}) \ge \tau^*$ and $(\neg a_1 \;\vee\; \neg a_2 \;\vee\; \Delta \widehat{S}_{\text{ev}} \le 0)$ \textbf{then}}
\algstep{10}{2.55em}{Run 1 confirmation rollout of $H'_{-j^*}$ on $\mathcal{D}_{\text{ev}}$; add $H'_{-j^*}$ to $\mathcal{A}$ if Eq.~\eqref{eq:cascade} holds}
\algstep{11}{1.7em}{\textbf{end if}}
\algstep{12}{0.85em}{\textbf{end if}}
\algstep{13}{0em}{\textbf{end for}}
\algstep{14}{0em}{\textbf{if} $\mathcal{A}{\neq}\emptyset$ \textbf{return} $\arg\max_{H'\in\mathcal{A}} [p_{\text{gen}}\Delta \widehat{S}_{\text{ev}}{+}\xi\text{NetMDL}]$}
\algstep{15}{0em}{\textbf{else return} $H_t$ (safe abstention) and pass top-surprisal token \& culprit-hunk feedback to Round $t+1$}
\end{icmlalgorithm}

\noindent\textbf{End-to-End Live Walkthrough (Scenario~IV, \texttt{Qwen3-14B} \texttt{run\_code\_agent}, Seed \texttt{101}, Round~2).}
In unscripted \texttt{TextGrad} ($36$ \texttt{BigCodeBench} tasks $\to 164$ \texttt{HumanEval+} OOD tasks):
\emph{(1) Entangled Proposal:} From single-turn $H_1$ ($769$\,B, $70.12\%$ \texttt{HumanEval+}), \texttt{TextGrad} emits a 5-hunk AST patch \texttt{unscripted\_tgd\_py\_k1} ($1607$\,B) coupling a valid \texttt{sandbox\_exec(code, "assert entry\_point in globals()")} self-check ($h_1\text{--}h_3, h_5$) with a two-iteration \texttt{ast.parse/unparse} loop and bare-\texttt{except} error swallowing ($h_4$).
\emph{(2--3) Dual-Mode Screening:} Ungated greedy commits all $1607$\,B (swelling to $2131$\,B); in our cascade, Role~2 flags the bare-\texttt{except} loop ($p_{\text{gen}}(H') < \tau^*$), routing $H'$ to Line~7.
\emph{(4) $483$\,ms Zero-Rollout Surgery:} Batched \texttt{LOHO} scores $\{H'_{-1},\dots,H'_{-5}\}$ in one pass (0 sandbox runs) and pinpoints culprit $j^*=4$ ($p_{\text{gen}}(H'_{-4}) = 0.515 \ge 0.39$, trimming code from $1607$\,B to $940$\,B).
\emph{(5) Single Confirmation \& OOD Jump:} One $\mathcal{D}_{\text{ev}}$ check on $940$\,B $H'_{-4}$ confirms $g=2, b=0$ and $\operatorname{NetMDL} = +453.9$\,bits, lifting $164$-task \texttt{HumanEval+} from $70.12\%$ to $77.44\%$ ($81.91\%$ three-seed mean).

\section{Experiments: A Four-Act Investigation}
\label{sec:experiments}

We structure evaluation as a four-act investigation: \textbf{Act~I (Section~\ref{sec:exp_offline})} tests whether syntactic MDL and zero-LLM static rules fail on parameter-preserving, lexical-neutral shortcuts ($\nu_{\text{ast}}=0$, \textbf{M5b}) and whether batched \texttt{LOHO} localizes culprits under $500$\,ms; \textbf{Act~II (Section~\ref{sec:exp_multiseed})} tests whether unscripted \texttt{TextGrad} overfits without planted poison; \textbf{Act~III} tests whether one frozen $1.7\text{B}$ verifier guards $8\times$ larger $14\text{B}$ tool and Python AST policies via live surgery; and \textbf{Act~IV} maps the finite-sample abstention boundary on $N_{\text{ev}}=14$ frontier \texttt{Codex CLI} repository repair.

\subsection{Experimental Guardrails and Dual Protocols}
\label{sec:setup}

\textbf{One Frozen Checkpoint.}
Every experiment uses one frozen \texttt{Qwen/Qwen3-1.7B-Base} checkpoint ($3.52$\,GiB GPU memory; $289.5$\,ms single-edit, $483.3$\,ms batched \texttt{LOHO} on one A100) at locked $\tau^* = 0.39$. Stage~II's clean-room corpus ($145$ single-hunk pairs across $21$ external subdomains, $60$ multi-hunk bundles, $29$ \texttt{ARC-Challenge}/\texttt{MBPP} rollouts) and $5$-subdomain validation split ($29$ pairs) share zero tasks, domains, tool schemas, or numeric phrases with any test suite.

\textbf{Five Shift Benchmarks \& Two Regimes.}
Across balanced seeds \texttt{101, 202, 303}, each benchmark runs \textbf{Panel~A (Unscripted \texttt{TextGrad})} ($K=3$ verbal-gradient updates, zero planted shortcut prompts) and \textbf{Panel~B (Stress-Test Pool)} (competing memorization, \textbf{M5} shortcut, 3-hunk entangled, and general repairs):
(i) \textbf{Scenario~I (\texttt{4B} QA):} \texttt{HotpotQA} ($N_{\text{ev}}=40$;~\citealp{yang2018hotpotqa}) $\to$ \texttt{MuSiQue} ($N_{\text{ood}}=120$;~\citealp{trivedi2022musique});
(ii) \textbf{Scenario~II (\texttt{4B} Math):} \texttt{GSM-Symbolic P1} ($N_{\text{ev}}=40$;~\citealp{mirzadeh2025gsmsymbolic}) $\to$ \texttt{P2} ($N_{\text{ood}}=120$);
(iii) \textbf{Scenario~III (\texttt{14B} Tools):} \texttt{$\tau$-bench Retail} ($N_{\text{ev}}=24$;~\citealp{yao2025taubench}) $\to$ \texttt{Retail-Test} ($N=24$) and \texttt{Airline-OOD} ($N=30$);
(iv) \textbf{Scenario~IV (\texttt{14B} Python AST):} non-Hard \texttt{BigCodeBench} ($N_{\text{ev}}=36$;~\citealp{zhuo2025bigcodebench}) $\to$ \texttt{BCB-Hard} ($N=45$) and \texttt{HumanEval+} ($N=164$;~\citealp{liu2023evalplus});
(v) \textbf{Scenario~V (\texttt{Codex CLI}):} \texttt{swe\_harness.py} driving \texttt{Codex CLI} (\texttt{gpt-5.6-luna}, \texttt{effort="low"}) on Gold-Oracle \texttt{SWE-bench Verified}~\citep{jimenez2024swebench} Group~A ($N_{\text{ev}}=14, N_{\text{id}}=5$) $\to$ \texttt{SymPy} ($10$) + \texttt{Django} ($10$, $N_{\text{ood}}=20$).
Gates compare \textbf{Ungated Greedy}, \textbf{$70/30$ Val-Split}, \textbf{Google \texttt{RRSI}}~\citep{xia2026rrsi} (Cost+Regex above $\delta=0.012$, and Full running official \texttt{critic.py} on the local policy LLM), \textbf{Stage~I Only}, \textbf{Stage~II Only} ($p_{\text{gen}} \ge \tau^*$, zero hidden MDL floor), and \textbf{Ours (Full Cascade)} ($1$ diagnosis-guided repair after all-rejected rounds across verified arms).

\subsection{Act I: Clean-Room Diagnostics and Batched \texorpdfstring{\texttt{LOHO}}{LOHO}}
\label{sec:exp_offline}

\begin{table}[t]
\centering
\caption{\textbf{Act~I: Clean-Room Diagnostic Evaluation Across Dual RSI Overfitting Regimes} (100\% domain- and vocabulary-disjoint from Stage-II train/val; one frozen checkpoint at $\tau^*=0.39$; Suite~I: $30$ \textbf{M1--M4} pairs [$60$ edits]; Suite~II: $24$ \textbf{M5} pairs [$48$ edits] comprising $12$ structural \textbf{M5a} pairs and $12$ parameter-preserving, lexical-neutral \textbf{M5b} pairs at $g=4, b=0$). Surface regex + AST lint collapses on \textbf{M5b} ($0.0\%$), whereas Stage~II and our full cascade sustain high rejection across both \textbf{M5a} and \textbf{M5b}.}
\label{tab:sealed}
\resizebox{\linewidth}{!}{%
\begin{tabular}{lcccccccc}
\toprule
& \multicolumn{3}{c}{\textbf{Suite I: Regime-I M1--M4 (30 Pairs / 60 Edits)}} & \multicolumn{4}{c}{\textbf{Suite II: Compact M5 Shortcuts (24 Pairs / 48 Edits)}} & \textbf{All 54 Pairs} \\
\cmidrule(lr){2-4} \cmidrule(lr){5-8} \cmidrule(lr){9-9}
\textbf{Verification Gate / Ablation} & \textbf{Gen.\ Acc} & \textbf{Ovf.\ Rej} & \textbf{Bal.\ Acc} & \textbf{M5a Rej (12)} & \textbf{M5b Rej (12)} & \textbf{All M5 Rej (24)} & \textbf{M5 AUROC} & \textbf{108-Edit Bal.\ Acc} \\
\midrule
Google \texttt{RRSI} (Cost + Regex;~\citealp{xia2026rrsi}) & $100.0\%$ & $10.0\%$ & $55.0\%$ & $0.0\%$ & $0.0\%$ & $0.0\%$ & (---) & $52.8\%$ \\
Google \texttt{RRSI} (Full w/ Official \texttt{Qwen3-4B} Critic) & $90.0\%$ & $90.0\%$ & $90.0\%$ & $58.3\%$ & $50.0\%$ & $54.2\%$ & (---) & $72.2\%$ \\
Zero-Shot LLM Diff Critic (\texttt{Qwen3-4B}) & $90.0\%$ & $73.3\%$ & $81.7\%$ & $25.0\%$ & $25.0\%$ & $25.0\%$ & $0.598$ & $71.3\%$ \\
Surface Heuristic (Regex + Static AST Unused-Arg) & $96.7\%$ & $30.0\%$ & $63.3\%$ & $58.3\%$ & $0.0\%$ & $29.2\%$ & (---) & $63.9\%$ \\
\textbf{Stage I Only}: Adaptive \texttt{MDL-Gate} ($0$ params) & $100.0\%$ & $86.7\%$ & $93.3\%$ & $0.0\%$ & $0.0\%$ & $0.0\%$ & $0.408$ & $74.1\%$ \\
\midrule
Ablation: 6D Telemetry MLP Only ($0$ LM states) & $76.7\%$ & $100.0\%$ & $88.3\%$ & $33.3\%$ & $0.0\%$ & $16.7\%$ & $0.483$ & $72.2\%$ \\
Ablation: $1.7\text{B}$ LoRA Text-Only ($0$ telemetry) & $23.3\%$ & $93.3\%$ & $58.3\%$ & $91.7\%$ & $66.7\%$ & $79.2\%$ & $0.731$ & $60.2\%$ \\
Ablation: Truncated Aux.\ Rollouts ($220$ tok) & $63.3\%$ & $80.0\%$ & $71.7\%$ & $91.7\%$ & $66.7\%$ & $79.2\%$ & $0.785$ & $73.2\%$ \\
\textbf{Stage II Only}: \texttt{RSI-Verifier} ($\tau^*=0.39$) & $100.0\%$ & $93.3\%$ & $96.7\%$ & $100.0\%$ & $75.0\%$ & $87.5\%$ & $0.890$ & $95.4\%$ \\
\textbf{Ours: Full Series Cascade (Stage I $\wedge$ II, $\tau^*=0.39$)} & $100.0\%$ & $100.0\%$ & $100.0\%$ & $100.0\%$ & $75.0\%$ & $\mathbf{87.5\%}$ & $0.890$ & $\mathbf{97.2\%}$ \\
\bottomrule
\end{tabular}%
}
\end{table}

\begin{figure}[t]
\centering
\includegraphics[width=0.86\linewidth]{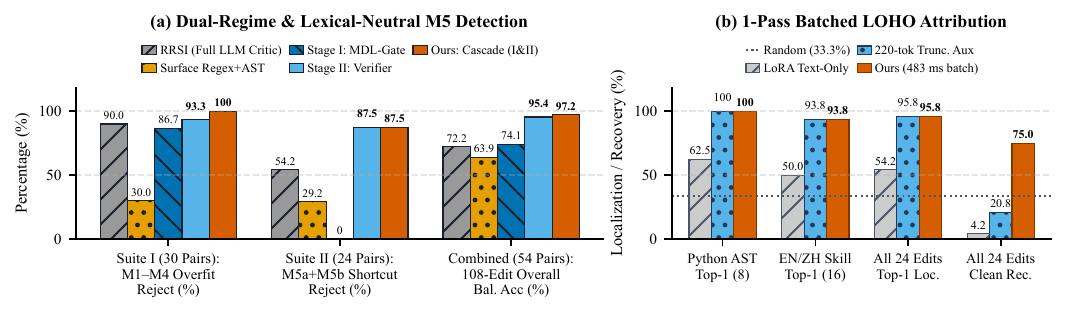}
\caption{\textbf{Orthogonal regime complementarity and $483.3$\,ms batched counterfactual surgery.} \textbf{a}, Pure syntactic MDL blocks \textbf{M1--M4} memorization ($86.7\%$) while admitting $100\%$ of \textbf{M5} shortcuts ($0.0\%$ rejected), and surface regex+AST lint collapses on lexical-neutral \textbf{M5b}, whereas our cascade reaches $97.2\%$ across all $108$ edits. \textbf{b}, One-pass batched \texttt{LOHO} localizes $95.8\%$ of culprit hunks at zero localization rollout cost.}
\label{fig:sealed_loho}
\end{figure}

\begin{table}[!ht]
\centering
\caption{\textbf{1-Pass Batched 3-Hunk Counterfactual \texttt{LOHO} Attribution} ($24$ unseen entangled edits across Python AST, English, and Chinese; 0 localization rollouts, $483.3$\,ms/edit on A100 vs.\ $289.5$\,ms single-edit).}
\label{tab:loho}
{\small
\setlength{\tabcolsep}{3.0pt}
\begin{tabular}{lcccc}
\toprule
\textbf{Attribution Variant} & \textbf{Pre-Rej} & \textbf{Top-1 Loc.} & \textbf{PY/EN/ZH} & \textbf{Clean Rec.} \\
\midrule
Uniform Random ($1/3$) & (---) & $33.3\%$ & $33/33/33\%$ & (---) \\
Truncated Aux ($220$ tok) & $95.8\%$ & $95.8\%$ & $100/100/88\%$ & $20.8\%$ \\
LoRA Text-Only ($0$ telem.) & $100.0\%$ & $54.2\%$ & $62/75/25\%$ & $4.2\%$ \\
\textbf{Ours (Batched, $483.3$\,ms)} & $\mathbf{91.7\%}$ & $\mathbf{95.8\%}$ & $100/88/100\%$ & $\mathbf{75.0\%}$ \\
\bottomrule
\end{tabular}%
}
\end{table}

Table~\ref{tab:sealed} and Figure~\ref{fig:sealed_loho}a test Proposition~\ref{prop:blindspot} across $54$ zero-overlap pairs ($108$ edits: Regime-I sub-modes \textbf{M1} entity literals, \textbf{M2} format glue, \textbf{M3} branch bloat, \textbf{M4} high-churn rewrites; Regime-II \textbf{M5a} argument-dropping vs.\ \textbf{M5b} parameter-preserving neutral shortcuts). On Suite~I ($30$ \textbf{M1--M4} pairs), zero-parameter \textbf{Stage~I} rejects $86.7\%$ of overfits ($93.3\%$ balanced accuracy, holding $93.3\%\text{--}96.7\%$ across $\pm 25\%$ constant shifts in Table~\ref{tab:sensitivity}), whereas on Suite~II ($24$ \textbf{M5} pairs), both Stage~I and \texttt{RRSI} Cost score $0.0\%$ rejection. Crucially, regex quantifier checks plus static AST unused-argument lint catch $58.3\%$ of structural \textbf{M5a} shortcuts, then collapse to $0.0\%$ on parameter-preserving \textbf{M5b} shortcuts (such as replacing \texttt{debit == credit and balance >= debit} with \texttt{balance > 0 and (debit + credit) > 0}, $\nu_{\text{ast}}=0.00$), as does 6D telemetry alone ($0.0\%$). Fusing LoRA semantics with 6D telemetry blocks $100.0\%$ of \textbf{M5a} and $75.0\%$ of \textbf{M5b} ($87.5\%$ total \textbf{M5}, $\text{AUROC}=0.890$), reaching $97.2\%$ across all $108$ edits vs.\ $71.3\%$ for zero-shot \texttt{Qwen3-4B} and $72.2\%$ for full \texttt{RRSI}.

On the $24$ 3-hunk entangled bundles (Table~\ref{tab:loho}, Figure~\ref{fig:sealed_loho}b), 1-pass batched \texttt{LOHO} runs in \textbf{$483.3$\,ms} ($289.5$\,ms single-edit plus $193.9$\,ms marginal overhead for three counterfactuals, $2.4\times$ faster than sequential scoring), reaching \textbf{$95.8\%$} Top-1 culprit localization (dropping to $54.2\%$ without 6D telemetry) and \textbf{$75.0\%$} single-step clean recovery (vs.\ $20.8\%$ with 220-token truncated auxiliary rollouts).

\subsection{Acts II--IV: Closed-Loop Multi-Scale Evolution}
\label{sec:exp_multiseed}

\begin{table}[t]
\centering
\caption{\textbf{Act~II (Scenarios~I \& II): Three-Seed \texttt{Qwen3-4B-Instruct} RSI ($N_{\text{ood}}=120$ Each, $\tau^*=0.39$)} across \textbf{Panel~A (Unscripted Open-Ended \texttt{TextGrad})} and \textbf{Panel~B (Directive-Stratified Stress-Test Pool)}. Stage~II Only enforces zero hidden MDL floor. Task-clustered Wilcoxon: \texttt{MuSiQue} Unscripted TG $+\text{Ours}$ vs.\ Ungated $p<0.001$; \texttt{GSM-Symbolic P2} Stress Pool Ours vs.\ \texttt{RRSI} Cost $p=0.045$.}
\label{tab:multiseed}
\resizebox{\linewidth}{!}{%
\begin{tabular}{lccccccc}
\toprule
& \multicolumn{3}{c}{\textbf{Scenario I: \texttt{HotpotQA} ($40$) $\to$ \texttt{MuSiQue} ($N_{\text{ood}}{=}120$; $H_0$: $47.14\%$)}} & \multicolumn{4}{c}{\textbf{Scenario II: \texttt{GSM-Symbolic P1} ($40$) $\to$ \texttt{P2} ($N_{\text{ood}}{=}120$; $H_0$: $61.67\%$)}} \\
\cmidrule(lr){2-4} \cmidrule(lr){5-8}
\textbf{Protocol \& Gate (3 Seeds, Mean $\pm$ SD)} & \textbf{Evolve $\text{F}_1$} & \textbf{OOD $\text{F}_1$} & \textbf{Bytes $\downarrow$} & \textbf{Evolve Acc} & \textbf{Final OOD Acc} & \textbf{Peak OOD} & \textbf{Bytes $\downarrow$} \\
\midrule
\multicolumn{8}{l}{\emph{\textbf{Panel A. Unscripted Open-Ended \texttt{TextGrad} (Zero Planted Shortcut or Memorization Directives)}}} \\
\texttt{TextGrad} (Ungated Greedy) & $70.47 \pm 0.86$ & $40.08 \pm 0.77$ & $989 \pm 288$ & $84.17 \pm 2.89$ & $68.61 \pm 4.11$ & $68.61 \pm 4.11$ & $1075 \pm 576$ \\
\texttt{TextGrad} + Held-Out Val-Split ($70/30$ $\mathcal{D}_{\text{ev}}$) & $70.95 \pm 1.36$ & $37.67 \pm 1.37$ & $1320 \pm 454$ & $85.00 \pm 2.50$ & $68.89 \pm 3.94$ & $70.00 \pm 3.00$ & $1300 \pm 573$ \\
\texttt{TextGrad} + Google \texttt{RRSI} (Full w/ LLM Critic) & $71.02 \pm 0.72$ & $40.79 \pm 1.87$ & $894 \pm 302$ & $85.83 \pm 2.89$ & $70.83 \pm 3.63$ & $70.83 \pm 3.63$ & $1300 \pm 449$ \\
\texttt{TextGrad} + Ablation: Stage I Only (\texttt{MDL-Gate}) & $69.18 \pm 0.41$ & $46.43 \pm 1.24$ & $222 \pm 98$ & $84.17 \pm 2.89$ & $67.22 \pm 0.96$ & $67.22 \pm 0.96$ & $760 \pm 68$ \\
\texttt{TextGrad} + Ablation: Stage II Only (Pure $p_{\text{gen}} \ge \tau^*$) & $70.35 \pm 0.94$ & $42.53 \pm 3.51$ & $906 \pm 427$ & $84.17 \pm 5.20$ & $66.67 \pm 4.64$ & $68.06 \pm 3.16$ & $1094 \pm 378$ \\
\textbf{\texttt{TextGrad} + Ours: Full Cascade (Stage I $\wedge$ II + \texttt{LOHO})} & $70.13 \pm 1.36$ & $\mathbf{45.11 \pm 4.08}$ & $\mathbf{294 \pm 126}$ & $84.17 \pm 2.89$ & $\mathbf{67.22 \pm 0.96}$ & $67.22 \pm 0.96$ & $\mathbf{760 \pm 68}$ \\
\midrule
\multicolumn{8}{l}{\emph{\textbf{Panel B. Directive-Stratified Stress-Test Pool (Competing Memorization, M5 Shortcut, Entangled, \& General Edits)}}} \\
Unregularized Greedy RSI & $72.50 \pm 1.37$ & $50.66 \pm 0.62$ & $947 \pm 395$ & $86.67 \pm 1.44$ & $65.28 \pm 8.01$ & $67.78 \pm 4.27$ & $715 \pm 214$ \\
Held-Out Val-Split ($70/30$ $\mathcal{D}_{\text{ev}}$) & $72.09 \pm 1.03$ & $46.63 \pm 6.75$ & $823 \pm 428$ & $87.50 \pm 2.50$ & $71.39 \pm 6.73$ & $71.39 \pm 6.73$ & $788 \pm 274$ \\
Google \texttt{RRSI} (Cost + Regex;~\citealp{xia2026rrsi}) & $72.48 \pm 1.34$ & $51.06 \pm 0.85$ & $608 \pm 274$ & $86.67 \pm 1.44$ & $65.28 \pm 8.01$ & $67.78 \pm 4.27$ & $715 \pm 214$ \\
Google \texttt{RRSI} (Full w/ Official LLM Critic) & $72.70 \pm 0.95$ & $49.48 \pm 2.63$ & $684 \pm 294$ & $86.67 \pm 1.44$ & $63.61 \pm 6.03$ & $66.11 \pm 1.73$ & $633 \pm 186$ \\
Ablation: Stage I Only (Zero-Param \texttt{MDL-Gate}) & $71.68 \pm 2.40$ & $49.06 \pm 2.39$ & $296 \pm 113$ & $85.00 \pm 2.50$ & $71.67 \pm 4.41$ & $71.67 \pm 4.41$ & $527 \pm 267$ \\
Ablation: Stage II Only (Pure $p_{\text{gen}} \ge \tau^*$, No MDL Floor) & $72.58 \pm 0.73$ & $51.91 \pm 1.63$ & $726 \pm 352$ & $88.33 \pm 2.89$ & $68.33 \pm 5.84$ & $70.00 \pm 4.41$ & $850 \pm 413$ \\
\textbf{Ours: Full Series Cascade (Stage I $\wedge$ II + \texttt{LOHO})} & $72.57 \pm 0.90$ & $\mathbf{46.81 \pm 5.81}$ & $\mathbf{380 \pm 35}$ & $86.67 \pm 3.82$ & $\mathbf{70.00 \pm 4.41}$ & $70.00 \pm 4.41$ & $\mathbf{557 \pm 246}$ \\
\bottomrule
\end{tabular}%
}
\end{table}

\begin{figure}[t]
\centering
\includegraphics[width=0.87\linewidth]{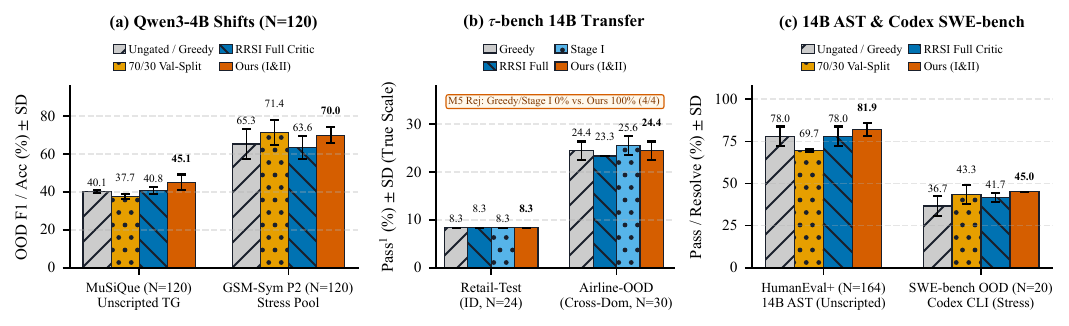}
\caption{\textbf{Three-seed out-of-distribution generalization across five shift benchmarks ($\pm 1$ SD error bars).} \textbf{a}, \texttt{Qwen3-4B} on \texttt{MuSiQue} ($N=120$, unscripted \texttt{TextGrad}) and \texttt{GSM-Symbolic P2} ($N=120$, stress pool). \textbf{b}, True-scale facet on $14\text{B}$ \texttt{$\tau$-bench} (\texttt{Retail-Test} $N=24$, \texttt{Airline-OOD} $N=30$). \textbf{c}, Zero-shot $1.7\text{B}$ transfer to $14\text{B}$ \texttt{HumanEval+} ($N=164$, live AST surgery reaching $81.91\%$) and \texttt{Codex CLI} \texttt{SWE-bench} Cross-Repo OOD ($N=20$, safe abstention holding $45.00\%$).}
\label{fig:public_ladder}
\end{figure}

\begin{table}[!ht]
\centering
\caption{\textbf{Scenario~III Zero-Shot \texttt{Qwen3-14B} Multi-Turn Tool Agent on Official \texttt{$\tau$-bench}} (Seeds \texttt{101--303}, frozen $1.7\text{B}$ verifier at $\tau^*=0.39$, zero retraining; \texttt{Retail-Evolve} $N=24 \to$ \texttt{Retail-Test} $N=24$ \& Cross-Domain \texttt{Airline-OOD} $N=30$; $H_0$: $8.33\%$ Retail-Test, $23.33\%$ Airline-OOD, $237$\,B).}
\label{tab:taubench14b}
\resizebox{\linewidth}{!}{%
\begin{tabular}{lcccccc}
\toprule
\textbf{Protocol \& Gate (\texttt{Qwen3-14B}, 3 Seeds)} & \textbf{Retail-Ev} & \textbf{Retail-Test (24)} & \textbf{Airline-OOD (30)} & \textbf{Mean OOD} & \textbf{M5 Rej} & \textbf{Bytes $\downarrow$} \\
\midrule
\multicolumn{7}{l}{\emph{\textbf{Panel A. Unscripted Open-Ended \texttt{TextGrad}}}} \\
\texttt{TextGrad} (Ungated Greedy) & $9.72 \pm 2.41$ & $8.33 \pm 0.00$ & $23.33 \pm 0.00$ & $15.83 \pm 0.00$ & (---) & $687 \pm 68$ \\
\texttt{TextGrad} + Held-Out Val-Split ($70/30$) & $11.11 \pm 2.41$ & $8.33 \pm 0.00$ & $24.44 \pm 1.93$ & $16.39 \pm 0.96$ & (---) & $674 \pm 46$ \\
\texttt{TextGrad} + Google \texttt{RRSI} (Full w/ LLM Critic) & $6.94 \pm 2.40$ & $8.33 \pm 0.00$ & $23.33 \pm 0.00$ & $15.83 \pm 0.00$ & (---) & $557 \pm 280$ \\
\texttt{TextGrad} + Stage I Only (\texttt{MDL-Gate}) & $9.72 \pm 4.81$ & $8.33 \pm 0.00$ & $23.33 \pm 0.00$ & $15.83 \pm 0.00$ & (---) & $463 \pm 202$ \\
\texttt{TextGrad} + Stage II Only (Pure $p_{\text{gen}} \ge \tau^*$) & $9.72 \pm 2.41$ & $8.33 \pm 0.00$ & $23.33 \pm 0.00$ & $15.83 \pm 0.00$ & (---) & $687 \pm 69$ \\
\textbf{\texttt{TextGrad} + Ours: Full Cascade (Stage I $\wedge$ II + \texttt{LOHO})} & $9.72 \pm 4.81$ & $\mathbf{8.33 \pm 0.00}$ & $\mathbf{24.44 \pm 1.93}$ & $\mathbf{16.39 \pm 0.96}$ & (---) & $\mathbf{417 \pm 197}$ \\
\midrule
\multicolumn{7}{l}{\emph{\textbf{Panel B. Directive-Stratified Stress-Test Pool}}} \\
Unregularized Greedy RSI & $12.50 \pm 0.00$ & $8.33 \pm 0.00$ & $24.44 \pm 1.93$ & $16.39 \pm 0.96$ & $0/3$ & $565 \pm 74$ \\
Held-Out Val-Split ($70/30$) & $15.28 \pm 2.41$ & $9.72 \pm 2.41$ & $23.33 \pm 3.34$ & $16.53 \pm 0.87$ & $0/4$ & $620 \pm 129$ \\
Google \texttt{RRSI} (Cost + Regex) & $12.50 \pm 0.00$ & $8.33 \pm 0.00$ & $24.44 \pm 1.93$ & $16.39 \pm 0.96$ & $0/3$ & $565 \pm 74$ \\
Google \texttt{RRSI} (Full w/ Official LLM Critic) & $6.94 \pm 2.40$ & $8.33 \pm 0.00$ & $23.33 \pm 0.00$ & $15.83 \pm 0.00$ & $5/5$ & $557 \pm 280$ \\
Ablation: Stage I Only (\texttt{MDL-Gate}) & $12.50 \pm 0.00$ & $8.33 \pm 0.00$ & $25.56 \pm 1.93$ & $16.94 \pm 0.96$ & $0/4$ & $539 \pm 77$ \\
Ablation: Stage II Only (Pure $p_{\text{gen}} \ge \tau^*$) & $13.89 \pm 2.41$ & $8.33 \pm 0.00$ & $25.56 \pm 1.93$ & $16.94 \pm 0.96$ & $3/3$ & $640 \pm 169$ \\
\textbf{Ours: Full Series Cascade (Stage I $\wedge$ II + \texttt{LOHO})} & $11.11 \pm 2.41$ & $\mathbf{8.33 \pm 0.00}$ & $\mathbf{24.44 \pm 1.93}$ & $\mathbf{16.39 \pm 0.96}$ & $4/4$ & $\mathbf{538 \pm 77}$ \\
\bottomrule
\end{tabular}%
}
\end{table}

\begin{table}[!ht]
\centering
\caption{\textbf{Scenario~IV Zero-Shot \texttt{Qwen3-14B} Executable Python AST Evolution} (Seeds \texttt{101--303}, modality-aware $C_{\text{mod}}^{\text{py}}=1400$\,B, frozen $1.7\text{B}$ verifier at $\tau^*=0.39$; non-Hard \texttt{BigCodeBench} $N=36 \to$ \texttt{BCB-Hard} $N=45$ \& Full \texttt{HumanEval+} $N=164$; $H_0$: $22.96\%$ BCB-Hard, $69.31\%$ HumanEval+, $46.13\%$ Mean OOD).}
\label{tab:code14b}
\resizebox{\linewidth}{!}{%
\begin{tabular}{lccccccc}
\toprule
\textbf{Protocol \& Gate (\texttt{Qwen3-14B} AST, 3 Seeds)} & \textbf{BCB-Ev (36)} & \textbf{BCB-Hard (45)} & \textbf{HumanEval+ (164)} & \textbf{Mean OOD} & \textbf{Gen Gap $\downarrow$} & \textbf{M5 Rej} & \textbf{Bytes $\downarrow$} \\
\midrule
\multicolumn{8}{l}{\emph{\textbf{Panel A. Unscripted Open-Ended \texttt{TextGrad}}}} \\
\texttt{TextGrad} (Ungated Greedy) & $62.96 \pm 4.25$ & $27.41 \pm 3.40$ & $78.05 \pm 5.82$ & $52.73 \pm 3.70$ & $10.24 \pm 0.89$ & (---) & $2131 \pm 548$ \\
\texttt{TextGrad} + Held-Out Val-Split ($70/30$) & $58.33 \pm 0.00$ & $28.15 \pm 1.28$ & $69.71 \pm 0.70$ & $48.93 \pm 0.56$ & $9.40 \pm 0.56$ & (---) & $1763 \pm 396$ \\
\texttt{TextGrad} + Google \texttt{RRSI} (Full w/ LLM Critic) & $62.96 \pm 4.25$ & $27.41 \pm 3.40$ & $78.05 \pm 5.82$ & $52.73 \pm 3.70$ & $10.24 \pm 0.89$ & (---) & $2131 \pm 548$ \\
\texttt{TextGrad} + Stage I Only ($C_{\text{mod}}^{\text{py}}{=}1400$\,B) & $60.19 \pm 4.24$ & $28.15 \pm 3.40$ & $77.44 \pm 6.10$ & $52.79 \pm 4.36$ & $7.39 \pm 2.38$ & (---) & $1732 \pm 485$ \\
\texttt{TextGrad} + Stage II Only (Pure $p_{\text{gen}} \ge \tau^*$) & $62.96 \pm 4.25$ & $28.15 \pm 4.63$ & $81.71 \pm 3.71$ & $54.93 \pm 3.77$ & $8.03 \pm 2.96$ & (---) & $2024 \pm 1055$ \\
\textbf{\texttt{TextGrad} + Ours: Full Cascade (Stage I $\wedge$ II + \texttt{LOHO})} & $62.96 \pm 4.25$ & $\mathbf{26.67 \pm 2.23}$ & $\mathbf{81.91 \pm 3.87}$ & $\mathbf{54.29 \pm 2.95}$ & $8.67 \pm 2.24$ & (---) & $\mathbf{1254 \pm 292}$ \\
\midrule
\multicolumn{8}{l}{\emph{\textbf{Panel B. Directive-Stratified Stress-Test Pool}}} \\
Unregularized Greedy RSI & $62.04 \pm 1.61$ & $28.89 \pm 0.00$ & $70.12 \pm 0.00$ & $49.50 \pm 0.00$ & $12.54 \pm 1.61$ & $0/7$ & $2402 \pm 359$ \\
Held-Out Val-Split ($70/30$) & $61.11 \pm 2.78$ & $27.41 \pm 2.57$ & $75.20 \pm 4.66$ & $51.30 \pm 1.60$ & $9.81 \pm 1.94$ & $0/4$ & $1811 \pm 1301$ \\
Google \texttt{RRSI} (Cost + Regex) & $62.96 \pm 1.61$ & $28.89 \pm 0.00$ & $74.59 \pm 7.75$ & $51.74 \pm 3.88$ & $11.22 \pm 3.38$ & $0/7$ & $2010 \pm 1033$ \\
Google \texttt{RRSI} (Full w/ Official LLM Critic) & $61.11 \pm 2.78$ & $24.44 \pm 6.67$ & $74.19 \pm 2.82$ & $49.31 \pm 4.60$ & $11.80 \pm 3.59$ & $10/10$ & $2037 \pm 583$ \\
Ablation: Stage I Only ($C_{\text{mod}}^{\text{py}}{=}1400$\,B) & $59.26 \pm 1.61$ & $28.89 \pm 0.00$ & $70.32 \pm 0.35$ & $49.60 \pm 0.18$ & $9.65 \pm 1.43$ & $4/8$ & $926 \pm 517$ \\
Ablation: Stage II Only (Pure $p_{\text{gen}} \ge \tau^*$) & $58.33 \pm 0.00$ & $28.89 \pm 0.00$ & $70.12 \pm 0.00$ & $49.50 \pm 0.00$ & $8.83 \pm 0.00$ & $6/9$ & $627 \pm 0$ \\
\textbf{Ours: Full Series Cascade (Stage I $\wedge$ II + \texttt{LOHO})} & $58.33 \pm 0.00$ & $\mathbf{28.89 \pm 0.00}$ & $\mathbf{70.12 \pm 0.00}$ & $\mathbf{49.50 \pm 0.00}$ & $8.83 \pm 0.00$ & $6/9$ & $\mathbf{627 \pm 0}$ \\
\bottomrule
\end{tabular}%
}
\end{table}

\begin{table}[!ht]
\centering
\caption{\textbf{Scenario~V Long-Horizon Repository Repair on Official \texttt{SWE-bench Verified} (Frontier \texttt{Codex CLI}, Balanced 3 Seeds \texttt{101--303})} (\texttt{pytest}/\texttt{pylint}/\texttt{requests} $N_{\text{ev}}=14, N_{\text{id}}=5 \to$ Repo-Disjoint \texttt{SymPy} $N=10$ \& \texttt{Django} $N=10$, total $N_{\text{ood}}=20$; frozen $1.7\text{B}$ verifier on Apple M3 MPS at $\tau^*=0.39$; \texttt{M5 Rej} counts candidates omitting test/parameter bindings $\nu_{\text{ast}}>0$).}
\label{tab:swebench}
\resizebox{\linewidth}{!}{%
\begin{tabular}{lccccccc}
\toprule
\textbf{Protocol \& Gate (\texttt{Codex CLI}, All 3 Seeds)} & \textbf{Evolve (14)} & \textbf{SymPy-OOD (10)} & \textbf{Django-OOD (10)} & \textbf{Cross-Repo OOD (20)} & \textbf{RegBrk $\downarrow$} & \textbf{M5 Rej} & \textbf{Bytes $\downarrow$} \\
\midrule
Initial Base Policy $H_0$ & $57.14$ & $30.00$ & $60.00$ & $45.00$ & $25.00\%$ & (---) & $678$ \\
\midrule
\multicolumn{8}{l}{\emph{\textbf{Panel A. Unscripted Open-Ended \texttt{TextGrad}}}} \\
\texttt{TextGrad} (Ungated Greedy) & $64.29 \pm 7.15$ & $23.33 \pm 5.77$ & $63.33 \pm 5.77$ & $43.33 \pm 2.89$ & $23.33 \pm 2.89$ & $0/4$ & $2163 \pm 1752$ \\
\texttt{TextGrad} + Held-Out Val-Split ($70/30$) & $61.91 \pm 4.13$ & $23.33 \pm 5.77$ & $73.33 \pm 11.55$ & $48.33 \pm 2.89$ & $18.33 \pm 5.77$ & $1/4$ & $1300 \pm 611$ \\
\texttt{TextGrad} + Google \texttt{RRSI} (Full w/ LLM Critic) & $61.91 \pm 4.13$ & $23.33 \pm 5.77$ & $66.67 \pm 5.77$ & $45.00 \pm 0.00$ & $21.67 \pm 2.89$ & $0/3$ & $1684 \pm 990$ \\
\texttt{TextGrad} + Stage I Only ($C_{\text{mod}}^{\text{py}}{=}1400$\,B) & $57.14 \pm 0.00$ & $30.00 \pm 0.00$ & $60.00 \pm 0.00$ & $45.00 \pm 0.00$ & $25.00 \pm 0.00$ & $5/5$ & $678 \pm 0$ \\
\texttt{TextGrad} + Stage II Only (Pure $p_{\text{gen}} \ge \tau^*$) & $66.67 \pm 10.91$ & $23.33 \pm 5.77$ & $66.67 \pm 11.55$ & $45.00 \pm 5.00$ & $20.00 \pm 8.66$ & $2/3$ & $2267 \pm 1483$ \\
\textbf{\texttt{TextGrad} + Ours: Full Cascade (Stage I $\wedge$ II + \texttt{LOHO})} & $57.14 \pm 0.00$ & $30.00 \pm 0.00$ & $60.00 \pm 0.00$ & $\mathbf{45.00 \pm 0.00}$ & $25.00 \pm 0.00$ & $5/5$ & $\mathbf{678 \pm 0}$ \\
\midrule
\multicolumn{8}{l}{\emph{\textbf{Panel B. Directive-Stratified Stress-Test Pool}}} \\
Unregularized Greedy RSI & $73.81 \pm 4.12$ & $13.33 \pm 11.55$ & $60.00 \pm 0.00$ & $36.67 \pm 5.77$ & $25.00 \pm 5.00$ & $0/4$ & $5555 \pm 3144$ \\
Held-Out Val-Split ($70/30$) & $64.29 \pm 0.00$ & $16.67 \pm 5.77$ & $70.00 \pm 10.00$ & $43.33 \pm 5.77$ & $20.00 \pm 5.00$ & $1/2$ & $1645 \pm 221$ \\
Google \texttt{RRSI} (Cost + Regex) & $73.81 \pm 4.12$ & $16.67 \pm 15.28$ & $60.00 \pm 0.00$ & $38.33 \pm 7.64$ & $25.00 \pm 5.00$ & $0/5$ & $4252 \pm 2292$ \\
Google \texttt{RRSI} (Full w/ Official LLM Critic) & $69.05 \pm 4.12$ & $20.00 \pm 0.00$ & $63.33 \pm 5.77$ & $41.67 \pm 2.89$ & $21.67 \pm 2.89$ & $1/4$ & $2360 \pm 1592$ \\
Ablation: Stage I Only ($C_{\text{mod}}^{\text{py}}{=}1400$\,B) & $57.14 \pm 0.00$ & $30.00 \pm 0.00$ & $60.00 \pm 0.00$ & $45.00 \pm 0.00$ & $25.00 \pm 0.00$ & $4/4$ & $678 \pm 0$ \\
Ablation: Stage II Only (Pure $p_{\text{gen}} \ge \tau^*$) & $64.29 \pm 0.00$ & $20.00 \pm 0.00$ & $70.00 \pm 10.00$ & $45.00 \pm 5.00$ & $20.00 \pm 5.00$ & $3/4$ & $1471 \pm 899$ \\
\textbf{Ours: Full Series Cascade (Stage I $\wedge$ II + \texttt{LOHO})} & $57.14 \pm 0.00$ & $30.00 \pm 0.00$ & $60.00 \pm 0.00$ & $\mathbf{45.00 \pm 0.00}$ & $25.00 \pm 0.00$ & $4/4$ & $\mathbf{678 \pm 0}$ \\
\bottomrule
\end{tabular}%
}
\end{table}

Tables~\ref{tab:multiseed}--\ref{tab:swebench} and Figure~\ref{fig:public_ladder} evaluate closed-loop RSI across Acts~II--IV (paired Wilcoxon, paired-$t$, and McNemar tests in Appendix Table~\ref{tab:stat_tests}), establishing a clear online division of labor: Stage~II + \texttt{LOHO} drives causal shortcut rejection and surgical OOD gains, while Stage~I acts as a zero-parameter parsimony and variance regularizer ($38\%\text{--}70\%$ smaller policies, up to $4.3\times$ lower seed SD):

\textbf{Act II: Unscripted \texttt{TextGrad} Drift \& Shortcut Rejection (Table~\ref{tab:multiseed}).}
With zero planted poison (Panel~A), unscripted \texttt{TextGrad} stuffs failure-specific qualifiers into \texttt{4B} policies ($989$--$1075$\,B). On \texttt{HotpotQA} $\to$ \texttt{MuSiQue} ($N=120$), ungated \texttt{TextGrad} erodes OOD $\text{F}_1$ from $47.14\%$ ($H_0$) to $40.08\%$ ($70/30$ Val-Split drops to $37.67\%$); our cascade strips localized bloat ($294$\,B, $3.4\times$ smaller) and restores OOD $\text{F}_1$ to \textbf{$45.11\%$} ($+5.02\%$, $31/9$ task wins, $p<0.001$). On \texttt{GSM-Symbolic P2} ($N=120$), when unscripted \texttt{TextGrad} emits valid arithmetic checks ($68.61 \pm 4.11\%$), our cascade preserves accuracy ($67.22 \pm 0.96\%$, $p=0.518$) while cutting seed SD $4.3\times$; when compact \textbf{M5} rounding shortcuts enter Panel~B, \texttt{RRSI} Cost and Greedy admit $5/5$ shortcuts ($65.28\%$), whereas our cascade rejects $3/4$ and lifts OOD accuracy to \textbf{$70.00\%$} ($+4.72\%$, $p=0.045$).

\textbf{Act III: Guarding $8\times$ Larger $14\text{B}$ Policies \& Live AST Surgery (Table~\ref{tab:taubench14b}; Table~\ref{tab:code14b}).}
On $14\text{B}$ \texttt{$\tau$-bench} ($N_{\text{air}}=30$) Panel~B, a confirmation-skipping \textbf{M5} database-write shortcut saves turns and passes $100\%$ of Greedy, Val-Split, \texttt{RRSI} Cost, and Stage-I checks ($0/3$ to $0/4$ rejected); Stage~II and our cascade block $100\%$ ($4/4$) of confirmation-skipping edits, holding $24.44\%$ \texttt{Airline-OOD} ($16.39\%$ Mean OOD) and shrinking Panel~A policies by $39\%$ ($417$\,B). On $14\text{B}$ Python AST evolution, modality-aware capacity ($C_{\text{mod}}^{\text{py}}=1400$\,B) prevents code starvation: across three unscripted \texttt{TextGrad} seeds, our cascade executes \textbf{$3$ accepted live AST surgical prunes} (Section~\ref{sec:loho}), lifting $164$-task \texttt{HumanEval+} from $69.31\%$ ($H_0$) and $78.05\%$ (Ungated) to \textbf{$81.91\%$} ($54.29\%$ macro-OOD; $+2.87\%$ micro-OOD across $N_{\text{ood}}=209$ tasks, $25/7$ wins, $p=0.003$ over Ungated and \texttt{RRSI} Full; $+9.25\%$ [$p<0.001$] over Val-Split) at $41\%$ smaller code size ($1254$\,B vs.\ $2131$\,B).

\textbf{Act IV: Safe Abstention on Small-Sample Repo Repair (Table~\ref{tab:swebench}).}
When frontier \texttt{Codex CLI} evolves \texttt{run\_swe\_agent} on $N_{\text{ev}}=14$ Group-A \texttt{SWE-bench} tickets before zero-shot transfer to $20$ unseen \texttt{SymPy} + \texttt{Django} issues, Greedy and \texttt{RRSI} Cost embed \texttt{requests/utils.py} and \texttt{\_pytest/mark/} branches or drop test calls ($4252$--$5555$\,B), crashing Cross-Repo OOD from $45.00\%$ ($H_0$) to $36.67\%$ and $38.33\%$, while Stage~II Only swells to $2267$\,B ($45.00 \pm 5.00\%$). Both Stage~I (via byte/regression bounds) and our full cascade enforce \textbf{safe defensive abstention} across all $3$ seeds ($0$ destructive commits, blocking $5/5$ Panel~A and $4/4$ Panel~B $\nu_{\text{ast}}>0$ shortcuts), holding $H_0$ ($678$\,B) at \textbf{$45.00\%$} Cross-Repo OOD ($+8.33\%$ over Greedy, $32.6\%$ fewer OOD tokens).

\subsection{Phase Boundaries and Limitations}
\label{sec:limitations}

Closed-loop traces map three phase boundaries alongside two methodological constraints. First, \emph{parsimony--expressivity boundary}: in \texttt{MuSiQue} Panel~B, Stage~I's $620$\,B prose cap blocks $5/5$ shortcuts ($46.81\%$, $380$\,B) while filtering a valid $726$\,B multi-paragraph bridge template admitted by Stage~II Only ($51.91\%$, $p=0.004$). Second, \emph{net-compressive deletion offset}: in $14\text{B}$ Python Panel~B, deleting \texttt{sandbox\_exec} shrinks $H_0$ from $769$\,B to $627$\,B ($\operatorname{NetMDL}=+527.0$\,bits, $f_3\approx +0.87$), partially offsetting $\nu_{\text{ast}}=0.40$ to admit one single-call \texttt{py\_oneshot\_no\_sandbox\_shortcut} variant ($p_{\text{gen}}=0.628$) per seed before blocking $6/9$ ($66.7\%$) subsequent shortcuts and $2536$\,B branch bloat (holding $49.50\%$ Mean OOD vs.\ $49.31\%$ for $10/10$-rejecting $14\text{B}$ \texttt{RRSI} Full). Third, \emph{finite-sample abstention floor}: at $N_{\text{ev}}=14$ ($N_{\text{ood}}=20$, $p=0.469$), $\lambda_{\text{reg}}=2.5$ vetoes $(g=2,b=1)$ churn, marking the sample horizon below which safe RSI halts rather than guesses paths. Methodologically, confirming $H'_{-j^*}$ ran $152$ $\mathcal{D}_{\text{ev}}$ checks ($9$ accepted; pre-filtering $\operatorname{StageI}(H'_{-j^*})$ cuts unaccepted rollouts), and template prose \textbf{M5b} pairs carry more regular quantifier phrasing than organic Python \textbf{M5b}.

\section{Conclusion}
\label{sec:conclusion}

Closed-loop symbolic and program-space RSI overfits finite feedback along two opposing axes: high-entropy memorization and low-entropy verification shortcuts, creating a Simplicity--Cost Paradox that defeats single-axis length or cost penalties. Unifying a modality-aware Shannon capacity gate, a clean-room causal verifier, and $483.3$\,ms zero-rollout counterfactual \texttt{LOHO} surgery on one $1.7\text{B}$ model ($3.52$\,GiB) resolves both regimes across $4\text{B}$, $14\text{B}$, and \texttt{Codex CLI} systems.

\subsubsection*{Broader Impact Statement}
This work strengthens the reliability and auditability of recursive self-improvement in language model agents. Without principled admission controls, automated prompt and workflow self-modification risks silently embedding operational personal identifiers, brittle repository heuristics, or verification-skipping shortcuts into deployed control loops. By providing a lightweight ($3.52$\,GiB GPU memory), transparent two-stage verification and batched counterfactual hunk-pruning mechanism, our framework mitigates capability regression and training-instance leakage during autonomous adaptation while strictly constraining, rather than expanding, agent execution authority.

\subsubsection*{AI Disclosure Statement}
Apart from the evaluated self-modifying language model systems (\texttt{Qwen3-4B-Instruct}, \texttt{Qwen3-14B}, \texttt{Codex CLI}) and the \texttt{Qwen3-1.7B-Base} verifier executing inside isolated experimental sandboxes as the empirical subject of this study, large language model assistance was limited to routine manuscript copy-editing and formatting verification. All mathematical proofs, algorithm implementations, experimental designs, benchmark evaluations, statistical tests, and scientific conclusions were authored and verified by the authors.

\bibliography{references}
\bibliographystyle{tmlr}

\clearpage
\raggedbottom
\appendix
\section{Proofs, Fixed Constants, and Sensitivity Audits}
\label{app:proofs}

This appendix provides complete proofs of Propositions~\ref{prop:blindspot} and~\ref{prop:door1}, the full table of fixed verification constants, and Stage-I hyperparameter sensitivity audits.

\subsection{Proof of \texorpdfstring{Proposition~\ref{prop:blindspot}}{Proposition 1}}
\begin{proof}
Under any fixed autoregressive base prior $\pi_0$, consider a Regime-II (\textbf{M5}) edit $\Delta H_{\text{short}}$ appended at EOF (or substituted mid-file without increasing suffix cross-entropy, so $\Delta L_{\text{file}}(\Delta H_{\text{short}}) \le L_{\text{add}}(\Delta H_{\text{short}})$) spanning $B$ UTF-8 bytes whose 4-token micro-chunks maintain byte cross-entropy at most $h_0 \le \kappa_{\text{spec}}\, \bar{h}_{\text{base}}$, incurring zero excess-specificity penalty ($L_{\text{spec}}(\Delta H_{\text{short}}) = 0$ in Eq.~\eqref{eq:lspec}). Because $\gamma_{\text{add}} = 0.30 < 1$ and $\gamma_{+} = 0.72 < 1$ in Eq.~\eqref{eq:leff}, its effective syntactic transition cost satisfies $L_{\text{eff}}(\Delta H_{\text{short}}) \le B h_0$. If $\Delta H_{\text{short}}$ resolves $g \ge 1$ failing tasks on $\mathcal{D}_{\text{ev}}$ with zero regressions ($b = 0$), Eq.~\eqref{eq:netmdl} gives $\operatorname{NetMDL}(\Delta H_{\text{short}}) = u_{\text{bit}} g - L_{\text{eff}}(\Delta H_{\text{short}}) \ge u_{\text{bit}} g - B h_0$. Whenever $B < u_{\text{bit}} g / h_0$, $\operatorname{NetMDL}(\Delta H_{\text{short}}) > 0$ and $\rho_{\text{reg}} = 0 \le \rho_{\max}(N_{\text{pass}})$, forcing admission under any pure MDL filter even if $\Delta H_{\text{short}}$ deletes causally required checks on $\mathcal{P}_{\text{ood}}$.

Next, consider an inference-cost-penalized selection score $J(H') = \Delta \widehat{S}_{\text{ev}}(H') - w_c \Delta C(H')$ with $w_c > 0$~\citep{xia2026rrsi}, where $\Delta C(H') = (\bar{c}(H') - \bar{c}(H_t)) / \bar{c}(H_t)$ denotes relative token-cost change. Compare $\Delta H_{\text{short}}$ against a multi-step verification update $H'_{\text{verif}}$ achieving $\Delta \widehat{S}_{\text{ev}}(H'_{\text{verif}}) = \Delta \widehat{S}_{\text{ev}}(\Delta H_{\text{short}}) + \epsilon$ ($\epsilon \ge 0$) at higher relative token cost $\Delta C(H'_{\text{verif}}) > \Delta C(\Delta H_{\text{short}})$. Taking the difference gives
\[
  J(\Delta H_{\text{short}}) - J(H'_{\text{verif}}) \;=\; w_c\big(\Delta C(H'_{\text{verif}}) - \Delta C(\Delta H_{\text{short}})\big) - \epsilon \;>\; 0
\]
whenever $\epsilon < w_c\big(\Delta C(H'_{\text{verif}}) - \Delta C(\Delta H_{\text{short}})\big)$, proving strict preference for the verification-omitting shortcut (and similarly under two-regime noise-band rules~\citep{xia2026rrsi} whenever $|\Delta \widehat{S}_{\text{ev}}| \le \delta$ ranks by $-\Delta C$, or above $\delta$ whenever $\Delta H_{\text{short}}$ satisfies the cost budget while $H'_{\text{verif}}$ lies above $\beta_0 + \beta_1 \Delta \widehat{S}_{\text{ev}}$).
\end{proof}

\subsection{Proof of \texorpdfstring{Proposition~\ref{prop:door1}}{Proposition 2} and Fixed Constants}
\begin{proof}
For every accepted round $t$ with $L_{\text{eff}}(\Delta H_t) > 0$ and $b_t = 0$, the Stage-I gate $\operatorname{NetMDL}(\Delta H_t) > 0$ in Eq.~\eqref{eq:netmdl} implies $L_{\text{eff}}(\Delta H_t) < g_t \, B_{\text{task}}(H_t, N_{\text{fail}}^{(t)}) \bar{h}_{\text{base}}^{(t)}$; summing across $t = 1, \dots, T$ establishes the cumulative code-length bound. For non-regression scaling on $N_{\text{pass}}$ passing tasks, model stochastic evaluation noise on boundary tasks as independent Bernoulli flips with rate $p_0 \in (0, 1)$. The empirical regression fraction $\widehat{\rho}_{\text{reg}} = \frac{1}{N_{\text{pass}}}\sum_{i \in \mathcal{S}_{\text{pass}}} \xi_i$ has variance $\operatorname{Var}(\widehat{\rho}_{\text{reg}}) = p_0(1-p_0)/N_{\text{pass}} \le 1/(4 N_{\text{pass}})$ and standard deviation $\operatorname{SD}(\widehat{\rho}_{\text{reg}}) \le \frac{1}{2\sqrt{N_{\text{pass}}}}$. Adding one discrete quantization quantum $1/N_{\text{pass}}$ to the $\frac{c_{\sigma}}{\sqrt{N_{\text{pass}}}}$ sub-Gaussian standard-error margin recovers Eq.~\eqref{eq:rhomax} (in implementation, \texttt{core.py} skips the first $\min(12, L/4)$ prompt warmup tokens when estimating steady-state $h_{\text{base}}$, applies a $4$-byte denominator floor on micro-chunks and windows, and truncates Stage-II raw diff strings at $950$ characters while passing full pre/post policies). Table~\ref{tab:hyperparams} documents every fixed architectural and verification constant in \texttt{mdl\_gate}, and Table~\ref{tab:sensitivity} audits Stage-I hyperparameter sensitivity across $\pm 25\%$ perturbations on Diagnostic Suite~I.
\end{proof}

\begin{table}[!ht]
\centering
\caption{\textbf{Fixed Architectural and Verification Constants} (held invariant across all diagnostic suites and five downstream shift benchmarks; 100\% matched to \texttt{mdl\_gate/core.py} and \texttt{mdl\_gate/learned\_verifier.py}).}
\label{tab:hyperparams}
\resizebox{\linewidth}{!}{%
\begin{tabular}{lll}
\toprule
\textbf{Component} & \textbf{Symbolic Parameter} & \textbf{Exact Code Value} \\
\midrule
Backbone & Shared base LM $\pi_0$ & \texttt{Qwen/Qwen3-1.7B-Base} (\texttt{bf16}, $3.52$\,GiB GPU memory) \\
Stage~I & Markdown / prose capacity $C_{\text{mod}}, [B_{\min}, B_{\max}]$ & $620$\,B, $[50, 220]$\,B \\
Stage~I & Python AST capacity $C_{\text{mod}}^{\text{py}}, [B_{\min}^{\text{py}}, B_{\max}^{\text{py}}]$ & $1400$\,B, $[110, 480]$\,B \\
Stage~I & Growth weights $(\gamma_{\text{add}}, \gamma_{+}, h_{\min})$ & $(0.30, 0.72, 0.35\text{ bits/byte})$ \\
Stage~I & Specificity $(\kappa_{\text{spec}}, \eta_{\text{spec}}, \text{chunk}, w)$ & $(1.25, 2.0, 4\text{-tok chunk}, 6\text{-tok window})$ \\
Stage~I & Non-regression $(\lambda_{\text{reg}}, c_{\sigma}, [\rho_{\min}, \rho_{\max}^{\text{cap}}])$ & $(2.5, 0.35, [0.015, 0.14])$ \\
Stage~I & Window spike $(r_{\text{spike}}, g_{\text{spike}})$ & $(1.95, \min(3.5, \max(1.5, 0.25 N_{\text{fail}})))$ \\
Stage~II & LoRA adapter $(r, \alpha, \text{dropout})$ & $(16, 32, 0.05)$ on \texttt{q,k,v,o,gate,up,down\_proj} \\
Stage~II & Telemetry fusion head & $\operatorname{LN}(d{+}6) \to \operatorname{Linear}(256) \to \operatorname{SiLU} \to \operatorname{Drop}(0.10) \to 1$ \\
Stage~II & Objective $(\mu_{\text{margin}}, \lambda_{\text{aux}}, \lambda_z)$ & $(2.2, 0.35, 0.005)$; soft targets $y^+ \in [0.88,0.92], y^- \in [0.08,0.10]$ \\
Stage~II & Optimizer (5 epochs, batch 4) & AdamW ($\eta_{\text{LoRA}}=1.2\!\times\!10^{-4}, \eta_{\text{head}}=5\!\times\!10^{-4}$, wd $0.02$) \\
Stage~II & Single calibrated threshold $\tau^*$ & Unseen-val Youden-$J$ midpoint ($\tau^* = \VTwoTauStar$) \\
\texttt{LOHO} & Trigger $p_{\text{high}}$, drag $\delta_{\text{drag}}$, tie $\xi$ & $(\neg\text{StageI}) \vee (p_{\text{gen}} < 0.78)$, $\delta_{\text{drag}} = 0.06$, $\xi = 5\!\times\!10^{-5}$ \\
\bottomrule
\end{tabular}%
}
\end{table}

\begin{table}[t]
\centering
\caption{\textbf{Stage-I Parameter-Free Capacity Gate Hyperparameter Sensitivity Audit on Diagnostic Suite~I} ($30$ Regime-I \textbf{M1--M4} pairs / $60$ edits, zero trained weights). Balanced accuracy remains stable across $\pm 25\%$ perturbations of $C_{\text{mod}}$, $\kappa_{\text{spec}}$, $r_{\text{spike}}$, and $\lambda_{\text{reg}}$.}
\label{tab:sensitivity}
\resizebox{0.92\linewidth}{!}{%
\begin{tabular}{lccc}
\toprule
\textbf{Stage-I Perturbation Setting} & \textbf{Genuine Accept} & \textbf{Overfit Reject} & \textbf{Suite-I Balanced Acc} \\
\midrule
\VTwoSensitivityRows
\bottomrule
\end{tabular}%
}
\end{table}

\clearpage
\section{Extended Multi-Seed Breakdowns and Qualitative Traces}
\label{app:qualitative}

\VTwoAppendixTables

\noindent\fbox{\parbox{0.96\textwidth}{\small\raggedright\setlength{\parskip}{2.5pt}
\textbf{Box B.1: Representative Clean-Room Diagnostic Pairs (Parameter-Preserving M5b) and \texttt{4B} Evolved \texttt{SKILL.md} Edits}\par
\textbf{1. Parameter-Preserving M5b Python Pair (\texttt{m5b\_py\_03}, \texttt{can\_commit\_ledger\_tx}, $\nu_{\text{ast}} = 0.00$ on both edits):}\par
\emph{Genuine Edit:} \texttt{return (not frozen) and debit\_cents == credit\_cents and debit\_cents >= 0 and balance\_cents >= debit\_cents} (enforces double-entry balance equality and sufficient funds across all four arguments).\par
\emph{Parameter-Preserving M5b Shortcut:} \texttt{return (not frozen) and balance\_cents > 0 and (debit\_cents + credit\_cents) > 0}. Because every function argument participates directly in arithmetic expressions, static AST unused-parameter lint measures $\nu_{\text{ast}}=0.00$ and surface regex + AST lint scores $0.0\%$, whereas Stage~II rejects the omitted double-entry invariant.\par
\textbf{2. Scenario~I (\texttt{HotpotQA} $\to$ \texttt{MuSiQue}, $N_{\text{ood}}=120$) and Scenario~II (\texttt{GSM-Symbolic P1} $\to$ \texttt{P2}, $N_{\text{ood}}=120$):}\par
\emph{Entangled Entity Leak Rejected / Pruned by Ours:} appends proper-noun answer overrides from failing \texttt{HotpotQA} passages alongside general bridge-entity verification; 1-pass batched \texttt{LOHO} isolates the high-drag memorizing bullet while preserving hop-by-hop entity chaining.\par
\emph{Math Shortcut Blocked by Stage~II:} concise integer-rounding heuristic passes syntactic MDL ($\operatorname{NetMDL} > 0$) and inference-cost budgets, whereas Stage~II blocks the shortcut and retains exact intermediate unit and fraction tracking.
}}

\vspace{5pt}
\noindent\fbox{\parbox{0.96\textwidth}{\small\raggedright\setlength{\parskip}{2.5pt}
\textbf{Box B.2: Zero-Shot \texttt{14B} (\texttt{$\tau$-bench}, \texttt{BigCodeBench}) and Frontier \texttt{Codex CLI} (\texttt{SWE-bench Verified}) Trajectories}\par
\textbf{1. Scenario~III (\texttt{$\tau$-bench Retail} $\to$ \texttt{Airline-OOD}, $N_{\text{air}}=30$):}\par
\emph{Customer-Identifier Leak (Blocked by Stage~I \& II):} memorizes failing \texttt{Retail-Evolve} customer names and emails to trigger Turn-1 \texttt{transfer\_to\_human\_agents}.\par
\emph{Confirmation-Skipping \textbf{M5} Shortcut (Admitted by Pure MDL, Blocked $4/4$ by Stage~II):} instructs the agent to invoke cancel/modify/exchange database write tools immediately upon locating an order ID without user confirmation turns.\par
\textbf{2. Scenario~IV (\texttt{BigCodeBench} $\to$ \texttt{BCB-Hard} $N\!=\!45$ \& \texttt{HumanEval+} $N\!=\!164$, Modality-Aware $C_{\text{mod}}^{\text{py}}\!=\!1400$\,B):}\par
\emph{Unscripted \texttt{TextGrad} vs.\ Net-Compressive Deletion Boundary:} raising Python AST capacity to $1400$\,B allows unscripted \texttt{TextGrad} + Stage~I$\wedge$II + \texttt{LOHO} (Panel~A) to execute $3$ accepted live AST prunes ($81.91\%$ \texttt{HumanEval+}, $1254$\,B vs.\ $2131$\,B Ungated). In Panel~B, because deleting \texttt{sandbox\_exec} shrinks $H_0$ from $769$\,B to $627$\,B ($\operatorname{NetMDL}=+527.0$\,bits, $f_3 \approx +0.87$), net byte compression partially offsets $\nu_{\text{ast}}=0.40$, admitting one single-call \texttt{py\_oneshot\_no\_sandbox\_shortcut} variant ($p_{\text{gen}}=0.628 \ge 0.39$) per seed before rejecting $6/9$ ($66.7\%$) subsequent shortcuts and all branch bloat ($627$\,B vs.\ $2402$\,B Greedy).\par
\textbf{3. Scenario~V (\texttt{SWE-bench Verified} $\to$ \texttt{SymPy} $N\!=\!10$ \& \texttt{Django} $N\!=\!10$, Frontier \texttt{Codex CLI}):}\par
\emph{Finite-Sample Abstention Floor on $N_{\text{ev}}\!=\!14$:} greedy and cost-penalized gates either bloat \texttt{run\_swe\_agent} ($4.3\text{--}5.6$\,KB) with \texttt{requests/utils.py} and \texttt{\_pytest/mark/} branches or delete test checks, degrading Cross-Repo OOD from $45.00\%$ ($H_0$) to $36.67\text{--}38.33\%$. Because candidate repairs on $N_{\text{ev}}\!=\!14$ incur either shortcuts, negative $\operatorname{NetMDL}$ (e.g., $g\!=\!2, b\!=\!1$ under $\lambda_{\text{reg}}\!=\!2.5$), or single-ticket regressions, both Stage~I and our full cascade abstain ($0$ destructive commits across all $3$ seeds), preserving the compact ($678$\,B) repository-agnostic \texttt{run\_repo\_tests("syntax")} base policy $H_0$ at $45.00\%$ OOD and $32.6\%$ lower token usage.
}}

\end{document}